\documentclass[]{interact}

\usepackage{newtxtext,newtxmath}
\usepackage{microtype,float,tabularx}
\usepackage{pdflscape,eso-pic}
\usepackage{listings}
\usepackage[section]{placeins}
\usepackage{xurl}
\usepackage[numbers,sort&compress]{natbib}
\bibpunct[, ]{[}{]}{,}{n}{,}{,}
\usepackage{hyperref}
\usepackage[nameinlink,noabbrev]{cleveref}

\hypersetup{
  pdftitle={A Hands-On Introduction to Modern Decoder-Only Transformers},
  pdfauthor={Yang He},
  pdfsubject={An implementation-grounded introduction to decoder-only Transformer fundamentals},
  pdfkeywords={decoder-only Transformer, language modeling, causal self-attention, RoPE, RMSNorm, SwiGLU, reproducibility, PyTorch},
  hidelinks
}
\graphicspath{{Figures/}}
\newcommand{\R}{\mathbb{R}}

\newcommand{\Nv}{N_{\mathrm v}}
\newcommand{\softmax}{\operatorname{softmax}}
\newcommand{\RMSNorm}{\operatorname{RMSNorm}}

\newcommand{\manuscriptfigurescale}{0.96}
\newenvironment{diagramframe}{%
  \setlength{\fboxsep}{5pt}\setlength{\fboxrule}{0.55pt}%
  \begin{lrbox}{\diagramcontents}%
  \begin{minipage}{\dimexpr\linewidth-2\fboxsep-2\fboxrule\relax}\centering
}{%
  \end{minipage}\end{lrbox}\fbox{\usebox{\diagramcontents}}%
}
\newsavebox{\diagramcontents}
\newenvironment{compactdiagramframe}{%
  \setlength{\fboxsep}{5pt}\setlength{\fboxrule}{0.55pt}%
  \begin{lrbox}{\diagramcontents}\ignorespaces
}{%
  \unskip\end{lrbox}\fbox{\usebox{\diagramcontents}}%
}
\newcolumntype{P}[1]{>{\raggedright\arraybackslash}p{#1}}
\newcolumntype{Y}{>{\raggedright\arraybackslash}X}
\newcommand{\abbreviationnote}[3]{%
  \par\noindent\hangindent=0.8em\hangafter=1%
  \textsuperscript{#1}#2: #3.\par\vspace{1.5pt}%
}

\makeatletter
\def\@maketitle{\thispagestyle{plain}
  \clearpage\null\bgroup
    \parindent0pt\vspace*{20pt}
    {\titlefont{\@title}\par}\vskip13pt
    {\authorfont\@author\par}\vskip13pt
  \egroup}
\def\ps@title{%
  \def\@oddhead{}\def\@evenhead{}%
  \def\@oddfoot{\hfil\thepage\hfil}%
  \let\@evenfoot\@oddfoot
  \let\@mkboth\@gobbletwo
  \let\sectionmark\@gobble
  \let\subsectionmark\@gobble}
\makeatother

\title{A Hands-On Introduction to Modern Decoder-Only Transformers\\[3pt]}
\author{
	\name{Yang He\textsuperscript{a}\thanks{CONTACT Yang He. Email: heyangho@gmail.com}}
	\affil{\textsuperscript{a}iMorphe Labs, Austin, TX, U.S.A.}
}

\begin{document}
\maketitle

\begin{abstract}
We follow one message through a modern decoder-only Transformer, from
byte-level subword tokenization to autoregressive generation and next-token
training. Equations and tensor shapes connect learned embeddings, causal
self-attention with pre-normalization and rotary position embeddings (RoPE),
SwiGLU feed-forward networks, and a tied vocabulary head to a single-file
PyTorch implementation. The 370,848-parameter model can be trained on a CPU.
Tests check individual operations, and a small synthetic corpus exercises the
full training-to-generation path. We compare the miniature model with
documented architectures and explain how caching, batching, and attention
kernels affect computation and memory.
\end{abstract}


\section{Introduction: from a message to a language model}
\label{sec:reply}

\begin{figure}[t]
  \centering
  \begin{compactdiagramframe}
  \includegraphics[scale=\manuscriptfigurescale]{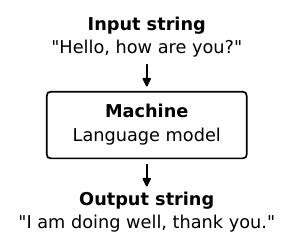}
  \end{compactdiagramframe}
  \caption{The message-to-reply task: a language model receives an input
  string and produces a reply.}
  \label{fig:interface}
\end{figure}

We type \texttt{User: Hello, how are you?} and soon see
\texttt{Assistant: I am doing well, thank you.} At first, the machine can remain
a black box, as in \cref{fig:interface}. Inside it, however, the reply is not
written in one step. A \emph{language model} assigns probabilities to possible
continuations of a token sequence. It chooses one token, appends it, and
predicts again. A large language model, or LLM, uses this idea with vastly more
parameters, data, and computation. Our model is a miniature language model:
large enough to reveal the mechanism, small enough to inspect and train on a
laptop.

\subsection{Historical and architectural context}

Neural language models learn conditional distributions over token sequences
\citep{bengio2003neural}. Modern Transformers grew from several earlier ideas. Recurrent
sequence-to-sequence models processed tokens in order while carrying a changing
hidden state \citep{sutskever2014sequence}. Attention allowed a decoder to
retrieve from all encoder states instead of relying on one fixed-size summary
\citep{bahdanau2015neural}. The original Transformer made attention the main
communication mechanism and removed recurrence and convolution from its
encoder--decoder architecture \citep{vaswani2017attention}. Decoder-only
generative pre-training then showed how a single causally masked stream could
learn left-to-right continuation \citep{radford2018improving}.

Subsequent decoder families have combined this topology with such choices as
pre-RMSNorm, rotary position representations, gated feed-forward networks, and
shared or grouped key/value heads
\citep{touvron2023llama,jiang2023mistral,grattafiori2024llama3}. Their precise
designs differ; ``modern'' in this paper names a representative, documented
baseline rather than a universal specification.

We choose that decoder-only form because a reply can be written as the
continuation of a formatted conversation. It also exposes the core shared with
other Transformer families: embeddings, attention, feed-forward networks,
residual paths, and normalization. In the original Transformer, encoder
self-attention can use the whole input sequence; the decoder additionally
uses cross-attention to retrieve encoder representations
\citep{vaswani2017attention}. Our compact baseline combines pre-normalization, RMSNorm,
RoPE, bias-free learned projections, and a gated feed-forward network.

The message-to-reply example is therefore broad enough to expose the decoder
core, but narrow enough that every learned matrix and tensor shape can be
inspected.

\subsection{Scope and approach}

The practical problem addressed here is reconstructing a modern decoder
without losing the connection between its mathematical definition and the
program that executes it. The paper assumes elementary vectors, matrix
multiplication, derivatives, and basic Python; previous study of Transformers
is unnecessary.

Following one message, we explain the decoder's mechanisms through equations,
tensor shapes, and a compact PyTorch implementation. Equation-linked tests
and documented experimental conditions support reproduction
\citep{pineau2021improving}. We also relate the miniature decoder to the
original Transformer and larger language-model systems, distinguishing
architectural choices from execution optimizations
\citep{vaswani2017attention,groeneveld2024olmo}.

\subsection{Paper organization}

\Cref{sec:tokens} converts the message into subword IDs and embedding vectors.
\Cref{sec:attention} derives position-aware causal self-attention, and
\cref{sec:block} assembles the decoder and explains generation.
\Cref{sec:training,sec:implementation} cover training, verification, and
efficient execution. \Cref{sec:modern} compares the miniature decoder with
representative architectures and states its limitations.
\Cref{sec:reproducibility} gives environment setup and code excerpts in the
same order as the main text.

\section{From text to vectors: tokenize and embed the message}
\label{sec:tokens}

A decoder never receives a string directly. The application first
formats the conversation as one sequence:
\begin{quote}\small\ttfamily
User: Hello, how are you?\newline
Assistant:
\end{quote}
Real chat systems usually use special control tokens for roles and boundaries.
Readable labels keep that idea visible here. The architecture does not
inherently know what \texttt{User:} or \texttt{Assistant:} means; training
examples teach the association.

\begin{figure}[t]
  \centering
  \begin{compactdiagramframe}
  \includegraphics[scale=\manuscriptfigurescale]{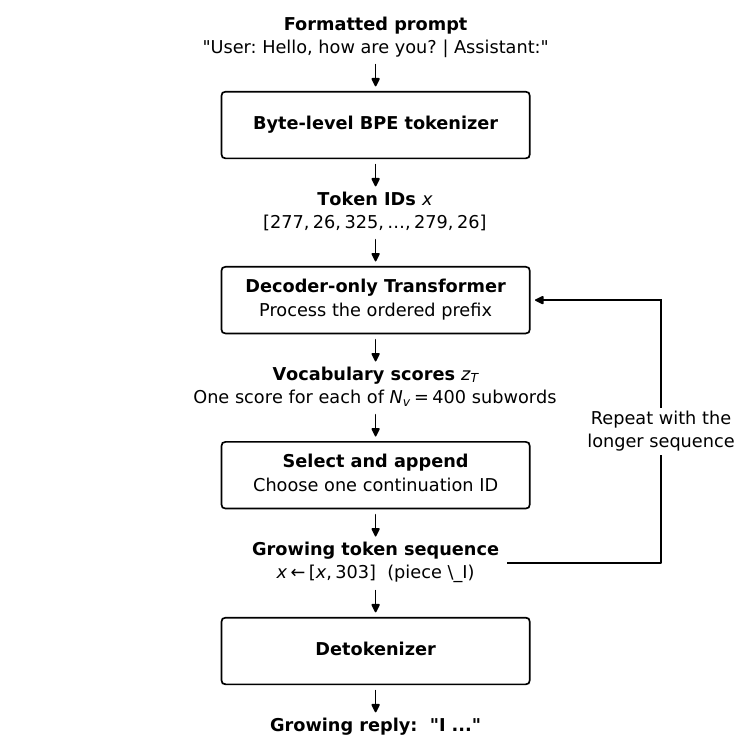}
  \end{compactdiagramframe}
  \caption{Inside the language-model application.
  Tokenization converts the formatted message to IDs. The decoder scores
  possible continuations, one ID is appended, and generation repeats with
  the longer sequence.}
  \label{fig:text-path}
\end{figure}

\Cref{fig:text-path} summarizes the message-to-reply loop. A tokenizer
converts the formatted text into integer IDs, and the decoder scores possible
next IDs. Selecting and appending one ID extends the input for the next step;
detokenization turns the growing sequence back into readable text.

\subsection{Map the formatted message to token IDs}

The decoder's tensor operations cannot act directly on a character string.
Tokenization gives the message a consistent numerical representation and
defines the units for next-token prediction.

A tokenizer first splits text into units called \emph{tokens}, then maps those
units to integer IDs in a finite vocabulary. Decoding the IDs reconstructs
displayable text. Before choosing an algorithm, we must therefore choose what
kind of unit an ID should represent. A fixed whole-word vocabulary is readable
but needs a fallback for unseen words; character or byte units cover more
inputs but create longer sequences. Subwords occupy a useful middle:
common fragments receive one ID, while rare
words split into reusable pieces \citep{sennrich2016neural,kudo2018sentencepiece}.

\begin{figure}[htbp]
  \centering
  \begin{diagramframe}
  \includegraphics[scale=\manuscriptfigurescale]{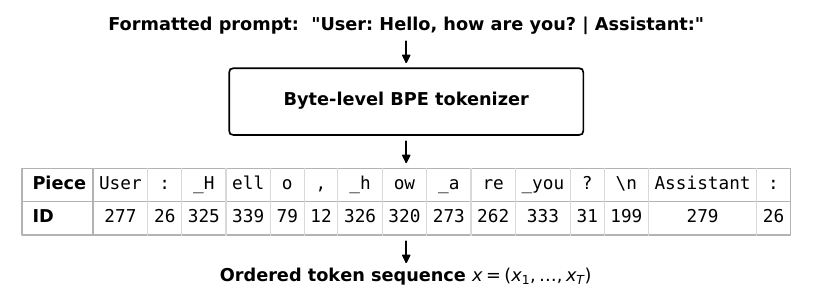}
  \end{diagramframe}
  \caption{The actual prompt becomes reversible subword IDs.}
  \label{fig:token-windows}
\end{figure}

We configure Hugging Face Tokenizers, a widely used
Rust-backed library, for byte-level byte-pair encoding (BPE)
\citep{huggingface2026tokenizers}. The byte alphabet guarantees coverage, and
training merges frequent adjacent units into longer pieces. We fit a local
400-entry vocabulary rather than load a pretrained tokenizer with tens of
thousands of entries: in this miniature model, such a large vocabulary would
make the tied embedding/output table dominate the parameter count.
We fit this tokenizer on the small dialogue corpus used in our example.
Once fitted, it returns both readable pieces and their integer IDs.
\Cref{fig:token-windows} shows this correspondence for the formatted message.
Decoding the IDs recovers the message.
\Cref{app:tokens} provides the complete
configuration and a short encode--decode check.

If the vocabulary contains $\Nv$ entries and this prompt produces $T$ pieces,
the tokenizer defines the discrete mapping
\begin{equation}
  \text{text}\ \mapsto\ x=(x_1,\ldots,x_t,\ldots,x_T),
  \qquad x_t\in\{0,\ldots,\Nv-1\}.
  \label{eq:token-ids}
\end{equation}
The sequence $x$ preserves token order. The decoder's next task is to turn
these discrete labels into vectors on which its learned transformations can act.

\FloatBarrier
\subsection{Give each token a learned vector representation}
\label{sec:embeddings}

The sequence $x$ in \cref{eq:token-ids} identifies the message's tokens, but
its integers are labels, not feature vectors: ID 20 is not intrinsically
twice as meaningful as ID 10. We therefore use each ID as an address into a
learned embedding table.
The embedding matrix $E\in\R^{\Nv\times D}$ assigns one
$D$-dimensional real-valued row to each vocabulary item. Here $D$ is the number
of learned feature coordinates per token, also called the model width; our
example uses $D=96$. It is not the vocabulary size or a count of human-defined
attributes. A larger $D$ provides more coordinates for representations but
also increases parameters and computation: the embedding table has $\Nv D$
entries and each $D$-by-$D$ projection has $D^2$. Width is therefore a
capacity--cost choice, not an automatic guarantee of better predictions.
Training adjusts each row of $E$ so that its coordinates jointly encode regularities
useful for predicting tokens; individual coordinates usually have no simple
standalone interpretation. The same ID initially
receives the same vector in every sentence. Attention will later make its
representation depend on the surrounding text.

Looking up one row per input ID gives the initial token representation
$X^{(0)}$, with one row per position and $D$ feature columns. The superscript
is a depth index: zero means that no decoder block has yet
transformed the embeddings.
\begin{equation}
  X^{(0)}_{t,:}=E_{x_t,:}\in\R^D,
  \qquad t=1,\ldots,T.
	\label{eq:lookup}
\end{equation}
\begin{equation}
  x=(x_1,\ldots,x_T)
  \ \xrightarrow{\text{row lookup in }E}\
  X^{(0)}\in\R^{T\times D}.
  \label{eq:token-embed}
\end{equation}

In PyTorch, \texttt{nn.Embedding} implements this row lookup.
\Cref{app:tokens} connects the tokenizer's IDs to a $[T,D]$ tensor.
The complete decoder initializes its embedding entries with standard deviation
0.02. Gradients from next-token training learn useful vectors; a randomly
initialized embedding does not yet encode linguistic knowledge
\citep{bengio2003neural}.

\section{Causal self-attention: let each token retrieve earlier information}
\label{sec:attention}

The lookup produces one vector per token, but those vectors have not yet
exchanged information. Predicting a continuation requires representations
that depend on the visible prefix, not just on individual IDs. Causal
self-attention supplies this exchange inside each decoder block, allowing
each position to retrieve information from itself and earlier positions,
but not from the future tokens it is meant to predict.

The $T\times D$ matrix of token representations carried from block to block
is called the \emph{residual stream}. Its name comes from \emph{residual
connections}, which retain the current representation and add a computed
update to it. For a decoder with $L$ blocks, we write $X^{(\ell)}$ for the
stream after block $\ell$ and abbreviate a generic block's input as $X$:
\begin{equation}
 X:=X^{(\ell-1)}\in\R^{T\times D},\quad \ell=1,\ldots,L.
 \label{eq:block-input}
\end{equation}
Thus the first block receives the embeddings, while every later block
receives the preceding block's output. We suppress the layer index on weights and normalization
modules within this generic block: each layer learns its own parameters,
shared across positions within that layer, not across depth.

\subsection{Normalize before attention}

Deep networks are easier to optimize when the scale entering a sublayer is
controlled. For one row vector $u\in\R^D$, RMSNorm computes
\begin{equation}
  \operatorname{rms}_{\varepsilon}(u)=
  \sqrt{\frac{1}{D}\sum_{r=1}^{D}u_r^2+\varepsilon},
  \qquad
  \RMSNorm(u)=g\odot\frac{u}{\operatorname{rms}_{\varepsilon}(u)},
  \label{eq:rmsnorm}
\end{equation}
where $\odot$ means elementwise multiplication: coordinate $r$ of the result
is multiplied by $g_r$. The vector $g\in\R^D$ is a learned feature scale,
initialized to ones, and $\varepsilon>0$ prevents division by zero.

LayerNorm subtracts each row's feature mean and rescales by its centered
standard deviation, with a stabilizing constant, before applying a learned
scale and shift \citep{ba2016layer}.
RMSNorm controls magnitude without re-centering, omitting the mean subtraction and
centered-variance calculation. The original study found task performance
comparable to LayerNorm in its evaluated settings \citep{zhang2019rmsnorm}.
This simpler scale-control rule suits a decoder that normalizes repeatedly
across depth. Our implementation adds no learned bias and accumulates the
mean square in float32 for numerical stability.

Where normalization acts is a separate design choice. The original
Transformer uses \emph{post-norm}: normalize the result after adding a
sublayer's output to its input \citep{vaswani2017attention}. We instead use
\emph{pre-norm}: normalize the input to a sublayer, compute the sublayer,
then add its result to the unnormalized residual stream. The input therefore
bypasses both normalization and the sublayer along an identity path, so
information and gradients have a direct route through successive blocks.
Analysis of LayerNorm-based Transformers found better-behaved gradients at
initialization with pre-norm \citep{xiong2020layer}. This motivates the
placement; LLaMA provides the architectural precedent for combining it with
RMSNorm \citep{touvron2023llama}. Our miniature decoder preserves this
pre-RMSNorm layout while reducing width and depth. Let
\begin{equation}
  X^{(\ell-1)}=X
  \ \xrightarrow{\RMSNorm}\
  \widetilde X=\RMSNorm(X)\in\R^{T\times D}.
  \label{eq:normalized-input}
\end{equation}
Here RMSNorm applies \cref{eq:rmsnorm} independently to each row of $X$:
each token has its own root mean square, but all rows use the same vector
$g$. Different normalization modules
in the model learn separate scale vectors; sharing is across rows within one
module.

\subsection{Multi-head attention: several views of the same input}

Predicting the next token can require several relationships at once: a
nearby phrase can guide the wording, while an earlier subject identifies
what the sentence is about. A single attention mechanism combines
information from the visible tokens using one set of weights for each
position.
\emph{Multi-head attention} runs several such mechanisms, called
\emph{heads}, in parallel, each with its own learned projections and
attention weights \citep{vaswani2017attention}. Different heads can
therefore emphasize different relationships in the same prefix.

\begin{figure}[htbp]
  \centering
  \begin{diagramframe}
  \includegraphics[scale=\manuscriptfigurescale]{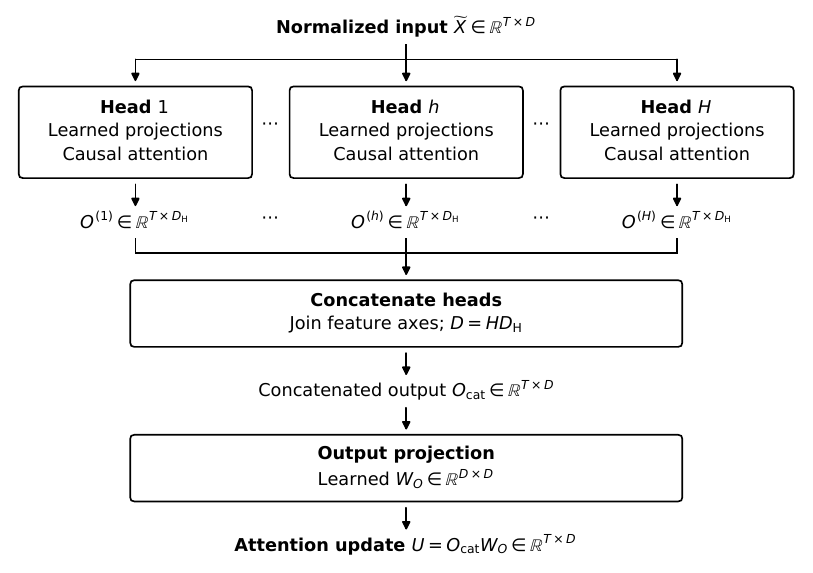}
  \end{diagramframe}
  \caption{Parallel attention heads receive the whole normalized input
  $\widetilde X$, each with its own learned query, key, and value projections.
  The superscript $h$ labels a head; its output $O^{(h)}$ has width
  $D_{\mathrm{H}}=D/H$. Concatenation along the feature axis forms
  $O_{\mathrm{cat}}$ of width $D$, and the learned output projection $W_O$
  mixes information across heads to produce the attention update
  $U=O_{\mathrm{cat}}W_O$.}
  \label{fig:parallel-heads}
\end{figure}

All heads receive the same normalized input $\widetilde X$. We use $H$
heads of common width $D_{\mathrm{H}}=D/H$. Here $D=96$, $H=4$, and
$D_{\mathrm{H}}=24$. Each head projects the \emph{whole}
$D$-dimensional input into a smaller space.
\Cref{fig:parallel-heads} summarizes these parallel paths and their combined
output. The recombination is developed later in \cref{eq:concat,eq:output-projection}.

\begin{figure}[t]
  \centering
  \begin{diagramframe}
  \includegraphics[scale=\manuscriptfigurescale]{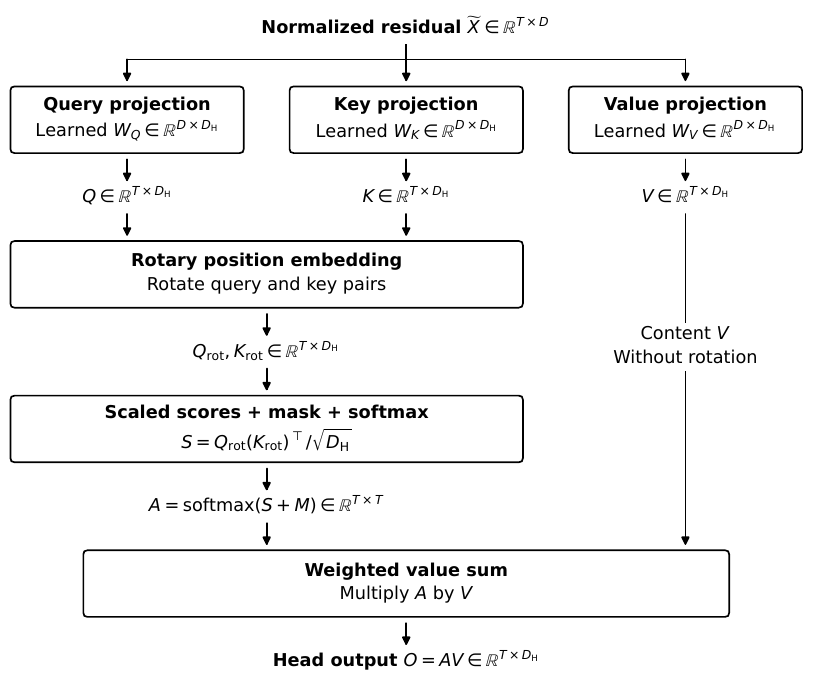}
  \end{diagramframe}
  \caption{The computation inside one of the parallel heads in
  \cref{fig:parallel-heads}, with the head index suppressed.
  The shared normalized input $\widetilde X$ produces $Q,K,V$ using this
  head's learned projections. RoPE rotates queries and keys; the causal
  attention weights mix the unrotated values to produce $O$. This output
  is one of the $O^{(h)}$ matrices concatenated in \cref{fig:parallel-heads}.}
  \label{fig:one-head}
\end{figure}

To see how one of these parallel computations works, we follow the single-head
path in \cref{fig:one-head} and suppress its index in the equations below.
The index returns when the outputs are joined in \cref{eq:concat}.
Each head uses three learned projections to form queries, keys, and values:
\begin{equation}
  Q=\widetilde XW_Q,\qquad
  K=\widetilde XW_K,\qquad
  V=\widetilde XW_V.
  \label{eq:qkv}
\end{equation}
Here $W_Q,W_K,W_V\in\R^{D\times D_{\mathrm{H}}}$ are three distinct
learned matrices, and $Q,K,V\in\R^{T\times D_{\mathrm{H}}}$.
The operation is called \emph{self-attention} because queries, keys, and
values all come from the same sequence. Our projections are bias-free:
no learned offset is added to their outputs.
A query represents what a position seeks, a key represents how a position can
be matched, and a value carries the content retrieved after matching.

For intuition, consider the prefix ``The kettle is red. Its color is''.
The last position might seek color information: its query supplies the search
criterion, the earlier representation of ``red'' supplies a matching key, and
its value supplies features useful for predicting a color. These are learned
vectors, not explicit questions or database labels, and training need not
assign this literal role to any individual head. Separate keys and values
allow the features used for matching to differ from the content retrieved.

\subsection{RoPE makes the comparison position-aware}

The lookup in \cref{eq:lookup} supplies token content but no explicit
distance between tokens. ``Dog bites person'' and ``Person bites dog'' use
the same words yet assign different roles. We therefore want a comparison
that can depend both on what tokens represent and on their relative
positions. Causal visibility distinguishes past from future; position
information additionally lets the model distinguish near from far and use
the displacement between two visible positions.

Before adding position information, we compare what position $i$ seeks with
the matching features at position $j$ using the dot product $q_i^\top k_j$.
Here $q_i$ and $k_j$ are the corresponding rows of $Q$ and $K$, written as
column vectors. The dot product multiplies corresponding coordinates and
sums them into one number. The matrix $QK^\top$ collects all these comparisons,
with $(QK^\top)_{ij}=q_i^\top k_j$; each row compares one query with every key.
RoPE rotates queries and keys so that their comparison also reflects relative
position. The next subsection explains how these comparisons determine which
value information is retrieved
\citep{vaswani2017attention,su2021roformer}.

The original Transformer adds fixed sinusoidal position vectors to the input
embeddings; learned absolute embeddings instead use a trainable vector for
each position \citep{vaswani2017attention}. RoPE makes relative displacement
explicit in the query--key dot product while preserving vector lengths
\citep{su2021roformer}. This geometry, its compatibility with cached decoding,
and its use in LLaMA motivate our choice \citep{touvron2023llama}.
Like fixed sinusoids, RoPE needs no learned position table.
Other relative-position methods remain possible: T5 adds learned
distance-dependent biases to query--key comparisons \citep{raffel2020exploring}.
RoPE can be evaluated beyond the training positions, but useful predictions
at those lengths are not guaranteed.

\begin{figure}[htbp]
  \centering
  \includegraphics[scale=\manuscriptfigurescale]{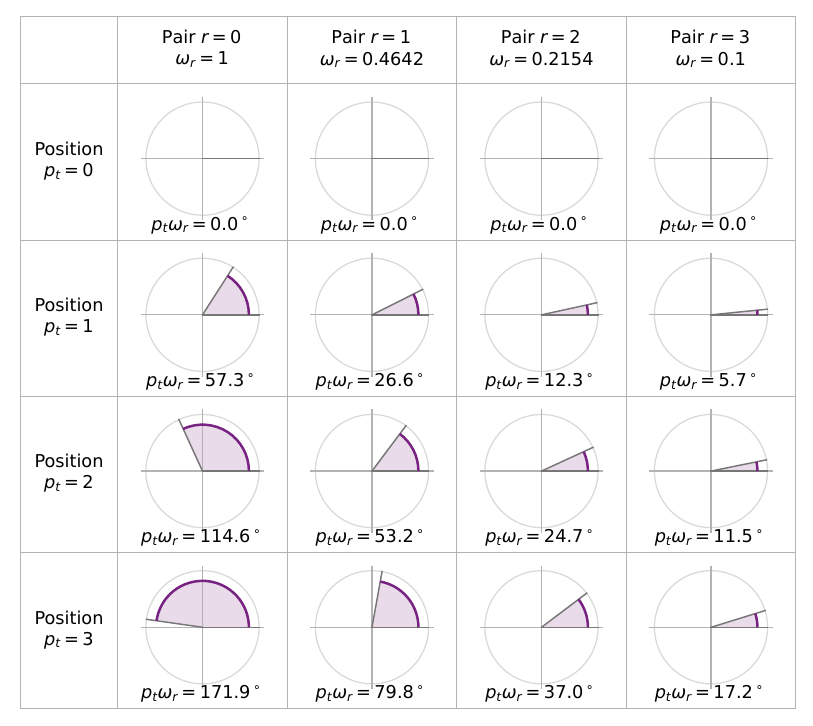}
  \caption{RoPE rotation angles across positions and feature pairs.
  Each shaded sector shows $p_t\omega_r$, measured
  counterclockwise from the positive horizontal axis.
  Rows use zero-based positions $p_t=0,1,2,3$ (token indices $t=1,2,3,4$);
  columns use pair indices $r=0,1,2,3$. With $D_{\mathrm H}=24$ and
  $\theta_{\mathrm R}=10{,}000$, the column frequencies are approximately
  $1$, $0.4642$, $0.2154$, and $0.1$ radians per position.
  Angles are displayed in degrees for readability, while the equations use
  radians. The same angle rotates both query and key pairs in
  \cref{eq:rope-rotation}. Higher-index pairs turn more slowly.}
  \label{fig:rope-intuition}
\end{figure}

RoPE requires even $D_{\mathrm{H}}$. For clarity, split the $D_{\mathrm{H}}$ coordinates into
$D_{\mathrm{H}}/2$ adjacent pairs. For this head, token $t$, and pair index
$r\in\{0,\ldots,D_{\mathrm{H}}/2-1\}$, the objects being rotated are two-component
column vectors:
\begin{equation}
 q_{t,r}=
 \begin{bmatrix}Q_{t,2r+1}\\Q_{t,2r+2}\end{bmatrix},
 \qquad
 k_{t,r}=
 \begin{bmatrix}K_{t,2r+1}\\K_{t,2r+2}\end{bmatrix}.
 \label{eq:rope-pairs}
\end{equation}
The coordinates on the right are entries of the full query/key vector; the
paired notation on the left groups two of them. We use one-based token
indices in the paper and zero-based rotary positions $p_t=t-1$, matching
\texttt{torch.arange} in the code. First define the rotation matrix
\begin{equation}
 R(\phi)=\begin{bmatrix}\cos\phi&-\sin\phi\\\sin\phi&\cos\phi\end{bmatrix}.
 \label{eq:rotation-matrix}
\end{equation}
The same position-dependent rotation acts on both query and key pairs:
\begin{equation}
 q_{t,r}^{\mathrm{rot}}=R(p_t\omega_r)q_{t,r},
 \qquad k_{t,r}^{\mathrm{rot}}=R(p_t\omega_r)k_{t,r}.
 \label{eq:rope-rotation}
\end{equation}
The frequency is $\omega_r=\theta_{\mathrm R}^{-2r/D_{\mathrm{H}}}$ with rotary base
$\theta_{\mathrm R}=10{,}000$ in this implementation. The rotary base is a
fixed hyperparameter, not a learned parameter. Advancing $t$ increases the angle at
frequency $\omega_r$, while increasing $r$ lowers that frequency, so different
coordinate pairs turn at different rates. \Cref{fig:rope-intuition} compares
the angles across positions and feature pairs, making the slower rotation
of higher-index pairs visible. Rotation preserves each pair's
length. Its relative-position property follows from
\begin{equation}
 \bigl(R(p_i\omega_r)q_{i,r}\bigr)^\top
 \bigl(R(p_j\omega_r)k_{j,r}\bigr)
 =q_{i,r}^\top R((j-i)\omega_r)k_{j,r}.
 \label{eq:rope-relative}
\end{equation}
Thus the full dot product, summed over pairs, depends on the relative
displacement $j-i$ as well as token content. For fixed unrotated queries and
keys, this dot product is unchanged by shifting both positions by the same
offset. This supplies the desired position-sensitive
comparison without changing vector lengths. Queries and keys rotate; values
remain unchanged \citep{su2021roformer,touvron2023llama}.
Reassembling the rotated pairs in their original coordinate order for each
row gives $Q_{\mathrm{rot}},K_{\mathrm{rot}}\in\R^{T\times D_{\mathrm{H}}}$,
the full matrices used in the score calculation below.

\Cref{app:attention} connects these per-head equations to the tensor layout
used by the implementation. We can now use the rotated queries and keys to
determine how much information each position retrieves.

\subsection{Scale, mask, and mix values}

The \emph{score matrix} $S\in\R^{T\times T}$ contains pairwise
compatibilities: entry $(i,j)$ says how strongly query $i$ matches key $j$,
before causal masking. Scores may be negative and do not sum to one.
The scaled dot products give
\begin{equation}
 S=\frac{Q_{\mathrm{rot}}K_{\mathrm{rot}}^\top}
 {\sqrt{D_{\mathrm{H}}}}\in\R^{T\times T}.
 \label{eq:attention-scores}
\end{equation}
Under the
heuristic assumptions that query and key coordinates are zero-mean,
unit-variance, and approximately independent, their dot product has variance
$D_{\mathrm{H}}$. Dividing by $\sqrt{D_{\mathrm{H}}}$ restores an order-one scale and reduces
premature softmax saturation \citep{vaswani2017attention}.

\begin{figure}[htbp]
  \centering
  \includegraphics[scale=\manuscriptfigurescale]{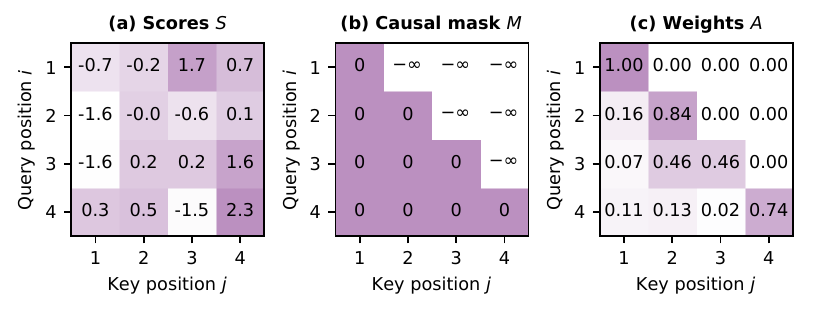}
  \caption{The matrices in \cref{eq:attention-scores,eq:causal-mask,eq:attention-weights}.
  (a) Illustrative scaled scores $S$ drawn from a standard normal
  distribution with NumPy seed 4. (b) Additive mask $M$, zero on and
  below the diagonal and $-\infty$ above it. (c)
  $A=\softmax(S+M)$, computed rowwise. Forbidden weights are
  zero and each unrounded row sums to one. Row $i$ is a query position and
  column $j$ a key position; the four positions are schematic, not the actual
  BPE sequence in \cref{fig:token-windows}.}
  \label{fig:causal-mask}
\end{figure}

The representation at position $i$ is used to predict the token at $i+1$,
so it must not retrieve that answer or any later token. The mask $M$
enforces this restriction:
\begin{equation}
  M_{ij}=\begin{cases}
    0,&j\le i,\\
    -\infty,&j>i.
  \end{cases}
  \label{eq:causal-mask}
\end{equation}
Thus row $i$ may use only keys already visible when predicting the next token.
Adding the mask before softmax makes forbidden weights exactly zero.
Masking followed by rowwise softmax converts the scores
into the \emph{attention matrix},
\begin{equation}
 \begin{gathered}
 A=\softmax(S+M)\in\R^{T\times T},\\
 A_{ij}=\frac{\exp(S_{ij}+M_{ij})}
 {\sum_{k=1}^{T}\exp(S_{ik}+M_{ik})}.
 \end{gathered}
 \label{eq:attention-weights}
\end{equation}
The exponential makes allowed weights positive, and division by their row
sum normalizes them. Entry $A_{ij}$ is the weight assigned to value row $j$
by query $i$. These weights are over input positions; vocabulary probabilities
will be produced only after the complete decoder. Finally the \emph{output matrix}
contains the retrieved feature vectors:
\begin{equation}
 O=AV\in\R^{T\times D_{\mathrm{H}}}.
 \label{eq:attention}
\end{equation}
In particular, $O_{i,:}=\sum_{j\le i}A_{ij}V_{j,:}$.
Each output row is a weighted average of visible value rows, not another
probability distribution over tokens.
\Cref{fig:causal-mask} follows the scores $S$ through the mask $M$ to the
weights $A$, showing how masking removes access to future positions.

The mathematical mask uses $-\infty$. In finite-precision code, our inspectable
path uses the smallest representable number as a practical surrogate; after a
stable float32 softmax its forbidden probabilities underflow to zero.
\Cref{app:attention} implements the score, mask, softmax, and value sum in
\cref{eq:attention-scores,eq:causal-mask,eq:attention-weights,eq:attention}.
This path returns attention weights when they are requested for inspection.

During ordinary training and generation, the module uses PyTorch's
scaled dot-product attention interface with causal masking enabled. PyTorch
selects a backend based on the inputs, device, and installed build, with a
general math implementation available as a fallback
\citep{pytorch2026sdpa}. This preserves the scaled-attention semantics, although
different kernels and reduction orders need not be bitwise identical. A test
compares the two paths within a numerical tolerance.

\subsection{Join the heads, project the result, and add the residual}

We now restore the head index: $O^{(h)}$ is the output of head $h$, obtained
from the preceding equations using that head's own learned matrices
$W_Q^{(h)},W_K^{(h)},W_V^{(h)}$. With $H$ heads and $D_{\mathrm{H}}=D/H$,
their outputs are concatenated:
\begin{equation}
  O_{\mathrm{cat}}=\operatorname{Concat}(O^{(1)},\ldots,O^{(H)})
  \in\R^{T\times D}.
  \label{eq:concat}
\end{equation}
Concatenation places the head outputs side by side without mixing their
coordinates. The learned output projection $W_O\in\R^{D\times D}$ lets each
output feature combine contributions from multiple heads in the residual
stream's coordinates:
\begin{equation}
  U=\operatorname{MHA}(\widetilde X)=O_{\mathrm{cat}}W_O
  \in\R^{T\times D}.
  \label{eq:output-projection}
\end{equation}
The concatenation and projection stages complete the parallel paths shown
in \cref{fig:parallel-heads}.

The projected result $U$ is an update, whereas $X$ is the original input
preserved along the residual path. Combining
\cref{eq:normalized-input,eq:attention,eq:concat,eq:output-projection}, the
complete path is \mbox{$X\mapsto\widetilde X\mapsto O^{(h)}\mapsto
O_{\mathrm{cat}}\mapsto U$}. All heads have now contributed, and the attention
sublayer returns to the original width $[T,D]$.

Before adding $U$ to the residual stream, we can apply \emph{dropout}, an
optional training regularizer. It randomly zeros entries of the update and
rescales retained entries by the inverse keep probability, discouraging the
network from relying on particular activations \citep{srivastava2014dropout}.
Dropout is disabled during evaluation, and the fitting demonstration in
\cref{app:reproduction} sets its probability to zero during training as well.
The residual update is
\begin{equation}
  Y=X+\operatorname{Dropout}(U).
  \label{eq:attention-residual}
\end{equation}
At evaluation time, or with dropout probability zero,
$Y=X+U$.
The identity term $X$ preserves a direct information and gradient path
\citep{he2016deep}. This normalization--sublayer--residual pattern occurs once
more in the feed-forward half of the block.

\section{Decoder and generation: transform features and produce a reply}
\label{sec:block}

Attention exchanges information across positions, but once its weights are
fixed its output is a weighted linear combination of values followed by a
linear projection. The first residual addition produces $Y$ in
\cref{eq:attention-residual}, which now combines each token's earlier features
with retrieved context. A feed-forward network (FFN) transforms this enriched
representation independently at each position: it expands the features,
applies a nonlinear gate, and projects them back to width $D$. For example,
features for a subject and a retrieved attribute can interact to form a new
local feature useful for predicting the next token. Attention itself is
already nonlinear through softmax; the FFN adds a distinct learned
transformation of features within each position.

\subsection{Use a position-wise SwiGLU feed-forward network}

We choose SwiGLU because its smooth, input-dependent gate lets one learned
feature projection modulate another, rather than applying a fixed threshold
as ReLU does. The original controlled GLU-variant experiments found benefits
over ReLU and GELU in their tested settings, and LLaMA adopted SwiGLU
\citep{shazeer2020glu,touvron2023llama}.
For a scalar $a$, its SiLU (also called Swish with $\beta=1$) activation is
\begin{equation}
  \operatorname{SiLU}(a)=a\sigma(a)=\frac{a}{1+e^{-a}}.
  \label{eq:silu}
\end{equation}
Here $\sigma$ is the logistic sigmoid. Applied to a vector, SiLU acts
coordinate by coordinate. For one normalized
row $u$ of $\RMSNorm(Y)$, the complete bias-free FFN is
\begin{equation}
  \operatorname{FFN}(u)=
  \left[\operatorname{SiLU}(uW_{\mathrm{gate}})
  \odot(uW_{\mathrm{up}})\right]W_{\mathrm{down}},
  \label{eq:ffn}
\end{equation}
where $W_{\mathrm{gate}},W_{\mathrm{up}}\in\R^{D\times D_{\mathrm{FFN}}}$
and $W_{\mathrm{down}}\in\R^{D_{\mathrm{FFN}}\times D}$ are learned matrices.
The input-dependent factor $\operatorname{SiLU}(uW_{\mathrm{gate}})$ modulates
the features in $uW_{\mathrm{up}}$ coordinate by coordinate. These gate values
are not probabilities: they can be negative or greater than one.
The same weights act on every row of $\RMSNorm(Y)$, so the FFN changes
features within a token without communicating between positions.

SwiGLU has three projection matrices instead of two. We use
$D_{\mathrm{FFN}}=8D/3=256$, giving $3DD_{\mathrm{FFN}}=8D^2$ weights, the same
count as a bias-free two-matrix $D$--$4D$--$D$ FFN. This controls parameter
count; it is not by itself a guarantee of equal execution time.

\Cref{app:decoder} maps the three learned matrices and elementwise gate to
PyTorch operations. Optional dropout acts after the down-projection, before
the residual addition.

\begin{figure}[htbp]
  \centering
  \begin{compactdiagramframe}
  \includegraphics[scale=\manuscriptfigurescale]{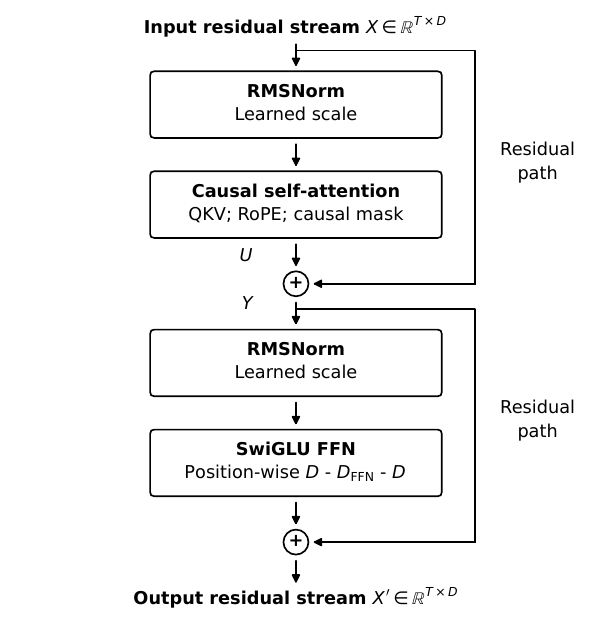}
  \end{compactdiagramframe}
  \caption{One pre-normalized decoder block. The residual stream keeps shape
  $[T,D]$ while attention communicates across positions and the SwiGLU FFN
  transforms each position. The first sum produces $Y$, which feeds both
  the second RMSNorm and the residual bypass around the FFN.}
  \label{fig:decoder-block}
\end{figure}

The second pre-norm residual update is
\begin{equation}
  X^{(\ell)}:=X'=Y+\operatorname{Dropout}\!\left(
       \operatorname{FFN}(\RMSNorm(Y))
     \right).
  \label{eq:ffn-residual}
\end{equation}
This completes the block shown in \cref{fig:decoder-block}:
$X\to Y\to X'$, all of shape $[T,D]$. Its two
RMSNorm modules have independent learned scales. Dropout acts on each
computed update before its residual addition.

\subsection{Stack blocks and score the vocabulary}

We stack decoder blocks so that successive rounds of retrieval and feature
transformation can refine each token's representation. Starting from
$X^{(0)}$ in \cref{eq:lookup}, use \cref{eq:ffn-residual} to obtain
each $X^{(\ell)}$. Applying $L$ blocks yields $X^{(L)}$, still
$[T,D]$. Only now, after building the decoder's internal representation, do we
ask it to score the possible next subwords. A final RMSNorm and learned
vocabulary projection provide this readout: the $D$ coordinates of a token's
contextual representation are learned features, not scores for the $\Nv$
candidate IDs. The projection associates a learned $D$-dimensional
\emph{output embedding} with each candidate and takes its dot product with
the normalized contextual vector to obtain a score.

We could learn a separate output table. Here input tokens and output
candidates share the same vocabulary, and their embedding vectors both have
width $D$. We choose \emph{weight tying}: the input table $E$ also supplies
the output embeddings \citep{press2017using}.
Row $E_{v,:}$ represents ID $v$ when it enters the model and provides the
scoring direction for ID $v$ when it is a candidate continuation. The decoder
learns to transform the prefix into a contextual vector suitable for these
comparisons. The projection ranks possible continuations; it does not undo
embedding lookup or reconstruct the input token.
Together, the dot products form the \emph{logit matrix} $Z$. A logit is an
unnormalized real-valued score, not a probability. Each of the $T$ rows
contains one score for each of the $\Nv$ possible next IDs:
\begin{equation}
  Z=\RMSNorm(X^{(L)})E^\top,
  \quad Z\in\R^{T\times\Nv}.
  \label{eq:logits}
\end{equation}
Specifically, entry $Z_{t,v}$ scores ID $v$ as the continuation after
$(x_1,\ldots,x_t)$. Row $Z_{t,:}$ therefore predicts $x_{t+1}$, not the
token already at position $t$. The final row
$z_T:=Z_{T,:}\in\R^{\Nv}$ is the distribution's score vector for continuing
the current prompt. The vocabulary softmax in \cref{sec:generation} converts
that vector into probabilities.

Sharing $E$ removes the $\Nv D$ parameters of a separate output table
(38,400 in our example), so the two roles together require $\Nv D$ rather
than $2\Nv D$ weights. During training, gradients from both roles update the
same parameter, coupling the learned input representations and output
scoring directions \citep{press2017using}. This is a useful parameter-sharing
constraint for our miniature model. It saves parameter storage while keeping
the same computation for scoring the vocabulary.

\begin{figure}[!t]
  \centering
  \begin{compactdiagramframe}
  \includegraphics[scale=\manuscriptfigurescale]{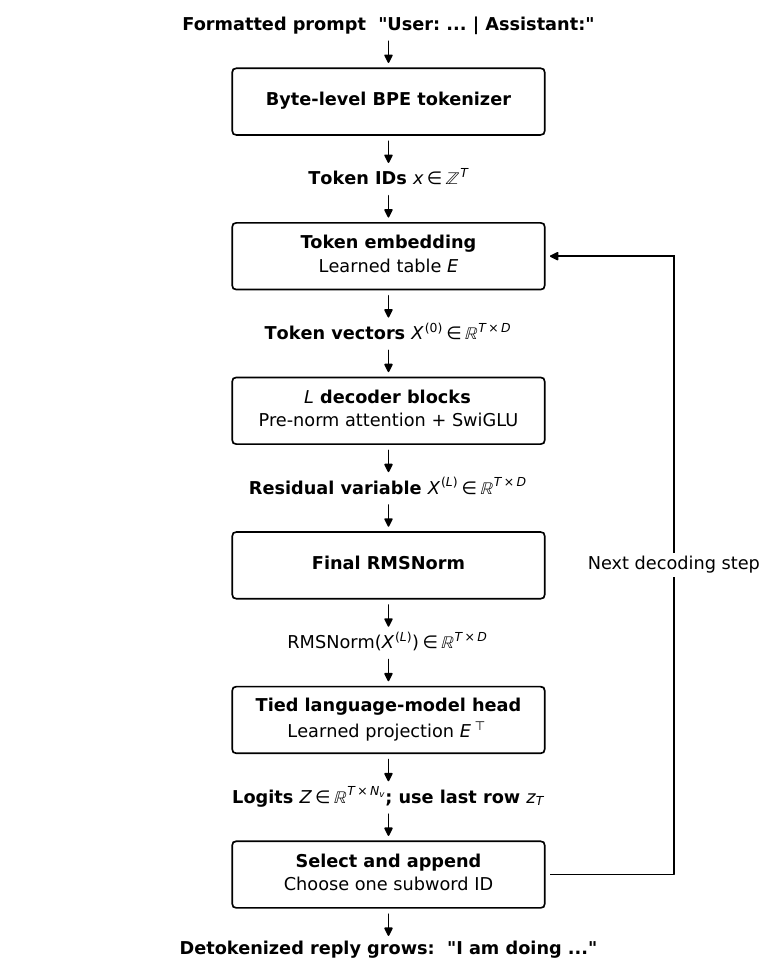}
  \end{compactdiagramframe}
  \caption{The complete decoder-only language model.
  RoPE acts inside attention, so the residual stream starts with token embeddings.}
  \label{fig:backbone}
\end{figure}

\Cref{fig:backbone} places these stages in the full generation loop, from
embedding lookup through vocabulary scoring and selection of the next ID.
The implementation combines embedding lookup, $L$ blocks, final normalization,
and vocabulary projection in that order. \Cref{app:decoder} gives this
forward path and its optional embedding-dropout step. For $B$ sequences
processed together, the output has shape
$[B,T,\Nv]$; \cref{sec:windows} develops this batch axis.

The current implementation computes all $T$ logit rows on every forward
pass. Training uses all rows against shifted targets, while generation uses
the final row for each sequence. After processing the prompt, a cached
implementation reuses earlier keys and values and can return logits of shape
$[B,1,\Nv]$ for each newly appended token. \Cref{sec:kv-cache,sec:rope-cache}
explain how caching preserves the prediction while avoiding repeated work.

\Cref{tab:parameters} gives the complete count of distinct learned
parameters for the demonstration configuration.
\begin{table}[htbp]
  \centering
  \caption{Distinct learned parameters for
  $\Nv=400$, $D=96$, $D_{\mathrm{FFN}}=256$, $H=4$, and $L=3$.}
  \label{tab:parameters}
  \fontsize{10}{12}\selectfont
  \begin{tabular}{lrr}
    \toprule
    Component & Formula & Parameters\\
    \midrule
    Tied token embedding and LM head & $\Nv D$ & 38,400\\
    Attention projections per block & $4D^2$ & 36,864\\
    SwiGLU projections per block & $3DD_{\mathrm{FFN}}$ & 73,728\\
    Two RMSNorm scales per block & $2D$ & 192\\
    Three decoder blocks & $3(110{,}784)$ & 332,352\\
    Final RMSNorm scale & $D$ & 96\\
    \midrule
    Total & & \textbf{370,848}\\
    \bottomrule
  \end{tabular}
\end{table}

The shapes summarize the division of work. Every residual addition remains
$[T,D]$; attention temporarily uses $[H,T,D_{\mathrm{H}}]$; the FFN temporarily uses
$[T,D_{\mathrm{FFN}}]$; only the language-model head changes the last dimension
to $\Nv$.

\subsection{Autoregressive generation appends one subword}
\label{sec:generation}

The final-row logits from \cref{eq:logits} describe one next-token decision.
Generation converts these scores into probabilities, chooses one ID, and
appends it to the prefix. Repeating the same process with the extended
prefix is \emph{autoregressive generation}.

For next-token logits $z\in\R^{\Nv}$, temperature $\tau>0$ gives
\begin{equation}
  p_v=\frac{\exp(z_v/\tau)}
  {\sum_{j=0}^{\Nv-1}\exp(z_j/\tau)},\qquad 0\le v<\Nv.
  \label{eq:sampling}
\end{equation}
Small $\tau$ sharpens the distribution; large $\tau$ flattens it. Greedy
decoding chooses the largest logit. Sampling instead draws a token at random
according to its probability. Unrestricted sampling is valid, but many
low-probability candidates can collectively receive substantial probability.
Restricting the candidate set is an optional decoding policy that suppresses
this tail and trades some diversity for more likely continuations; it does
not change the model's vocabulary or guarantee a better answer
\citep{holtzman2020curious}.

Top-$k$ sampling retains the highest-scoring $k$ candidates (including cutoff
ties in our implementation). Top-$p$ sampling uses a cutoff $p_{\mathrm{cut}}$:
for $0<p_{\mathrm{cut}}<1$, our rule retains the
descending-probability prefix through the first token whose cumulative
probability exceeds $p_{\mathrm{cut}}$; $p_{\mathrm{cut}}=1$ disables this filter
\citep{holtzman2020curious}. If $\mathcal S$ is the nonempty set retained by
these filters, sampling must renormalize the remaining probabilities:
\begin{equation}
 \widehat p_v=
 \begin{cases}
 p_v/\sum_{j\in\mathcal S}p_j,&v\in\mathcal S,\\
 0,&v\notin\mathcal S.
 \end{cases}
 \label{eq:filtered-sampling}
\end{equation}
The implementation sets excluded logits to $-\infty$ and applies softmax
again before drawing one ID from the resulting categorical distribution. When both filters are requested,
top-$p$ is applied to the already top-$k$-filtered distribution.

The configured context limit $T_{\max}$ is the maximum number of input
positions per forward pass; our example uses $T_{\max}=64$. The actual
input length $T$ may be shorter, but must satisfy $T\le T_{\max}$.
The simplest decoding rule is greedy generation: keep the most recent tokens
that fit within this limit, compute their logits, append the ID with
the largest final-row score, and repeat. Inference uses evaluation mode,
which disables dropout, and does not record gradients. \Cref{app:generation}
gives this loop in PyTorch. The repository's generation method also supports
temperature, top-$k$, and top-$p$ sampling; retaining one candidate gives the
same greedy choice when the largest logit is unique.

The leading batch dimension lets generation run several sequences together;
for one conversation, $B=1$. Detokenization of all accumulated IDs produces
the displayed string. An end token or length limit must stop the loop; the
architecture itself has no concept of being finished.

\section{Training: learn from known sequences and verify the model}
\label{sec:training}

We have now seen how the decoder extends a prefix using its current
parameters. Training adjusts those parameters using known text: at each
position, the observed next token supplies a target for the model's
prediction. Teacher forcing lets us evaluate these predictions together;
cross-entropy then measures their agreement with the observed text and
supplies the loss for a parameter update.

\subsection{Predict the next token with teacher forcing}
\label{sec:windows}

Consider a known token sequence $(x_1,\ldots,x_{T+1})$. Starting with its
first token $x_1$, follow the autoregressive prediction process in
\cref{sec:generation}. At position $t$, the model reads $(x_1,\ldots,x_t)$.
Applying the softmax in \cref{eq:sampling} to its logit row $Z_{t,:}$, with
temperature $\tau=1$ and no candidate filtering, gives $p_{t,v}$: the
probability that vocabulary ID $v$ follows this prefix. Instead of selecting
a token from the model's distribution for the next step, supply the observed
token $x_{t+1}$. This is \emph{teacher forcing}. The known next token is
$y_t=x_{t+1}$, and $p_{t,y_t}$ is the probability assigned to that answer.

\begin{figure}[htbp]
  \centering
  \includegraphics[scale=\manuscriptfigurescale]{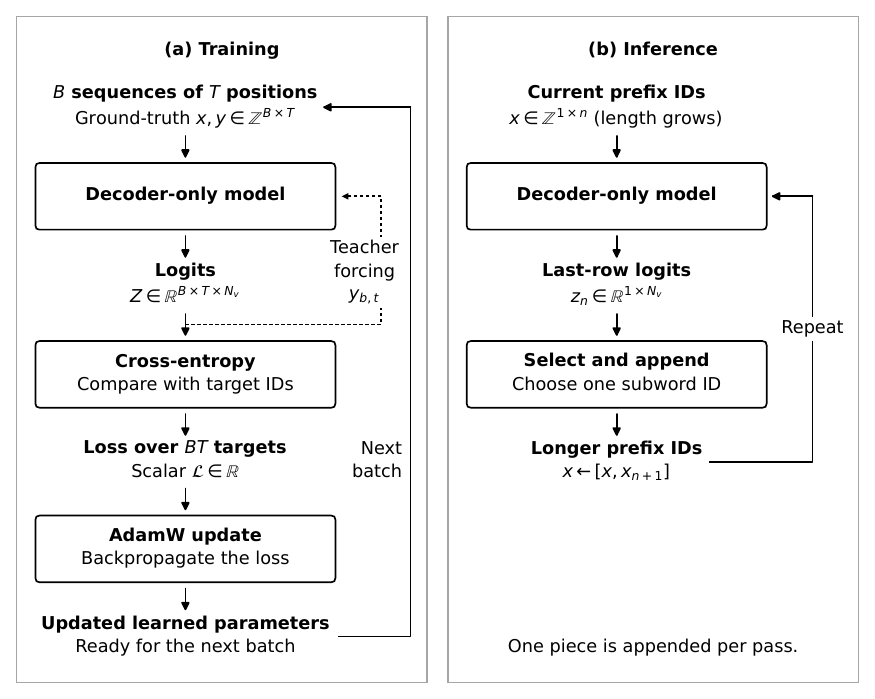}
  \caption{The two uses of the same decoder. (a) Teacher forcing supplies
  observed next tokens in the dashed conceptual loop; logits feed
  cross-entropy directly. All $T$ positions are evaluated together before
  one batch loss and parameter update. The outer training return starts
  the next batch using the updated parameters. (b) Inference selects one ID from the final-row
  prediction and repeats with a longer prefix without changing parameters.
  At prefix length $n$, the inference panel retains the $B=1$ batch axis:
  its $z_n\in\R^{1\times\Nv}$ is the batched view of the final-row score
  vector $z_T\in\R^{\Nv}$ defined after \cref{eq:logits}, with $T=n$.}
  \label{fig:training-generation}
\end{figure}

Teacher forcing need not execute these steps one at a time. Since the input
tokens $(x_1,\ldots,x_T)$ are already known, the decoder can compute all $T$
logit rows in one forward pass. The causal mask in \cref{eq:causal-mask}
still restricts position $t$ to its prefix $(x_1,\ldots,x_t)$, preventing it
from reading the future occurrence it must predict.
The model therefore computes all $p_{t,v}$ in parallel, while the
corresponding targets are
$(y_1,\ldots,y_T)=(x_2,\ldots,x_{T+1})$.
\Cref{fig:training-generation} contrasts teacher-forced training with
generation. Its training panel also shows the loss and parameter-update
stages developed in \cref{sec:loss}.

For efficiency, a \emph{batch} processes $B$ sequences together. Stacking
their length-$T$ input arrays adds a batch axis, giving shape $[B,T]$; the
targets are stacked in the same order. Target $y_{b,t}$ is the observed ID
immediately following position $t$ in sequence $b$. Attention stays within each row,
never across sequences. Here $T$ counts input positions, $B$ counts
sequences, and $BT$ counts the terms used in the training loss. Our example
uses $T=T_{\max}=64$. \Cref{tab:training-shapes} summarizes the batched
shapes; \cref{app:windows} gives the slicing and stacking implementation.
\begin{table}[H]
  \centering
  \caption{One input sequence and a batch of $B$ sequences. Each sequence
  has $T$ input positions and $T$ corresponding next-token targets.}
  \label{tab:training-shapes}
  \fontsize{10}{12}\selectfont
  \begin{tabular}{lll}
    \toprule
    Quantity & One sequence & Training batch\\
    \midrule
    Input IDs & $[T]$ & $[B,T]$\\
    Token/Residual vectors & $[T,D]$ & $[B,T,D]$\\
    Head tensors & $[H,T,D_{\mathrm{H}}]$ & $[B,H,T,D_{\mathrm{H}}]$\\
    Logits & $[T,\Nv]$ & $[B,T,\Nv]$\\
    Targets & $[T]$ & $[B,T]$\\
    \bottomrule
  \end{tabular}
\end{table}

\FloatBarrier

\subsection{Use cross-entropy and backpropagation}
\label{sec:loss}

To compute a batch loss, add the sequence index $b$ to the probabilities
introduced in \cref{sec:windows}, giving $p_{b,t,v}$.
Let $Z_{b,t,v}$ be the vocabulary logit for ID $v$ at position $t$ in batch
row $b$, as produced by the batched version of \cref{eq:logits}. With
temperature one and no candidate filtering, the probability for vocabulary
item $v$ and the probability assigned to the known answer $y_{b,t}$ are
\begin{equation}
 p_{b,t,v}=\frac{\exp Z_{b,t,v}}{\sum_{j=0}^{\Nv-1}\exp Z_{b,t,j}},
 \qquad p_{b,t,y_{b,t}}=\left.p_{b,t,v}\right|_{v=y_{b,t}}.
 \label{eq:target-probability}
\end{equation}

Conditioned on the first token, the probability assigned to the remaining
observed sequence is the product of its next-token probabilities in
\cref{eq:target-probability}. Maximizing this likelihood is
equivalent to minimizing its negative logarithm, which turns the product
into a sum of next-token losses \citep{bengio2003neural}. Averaging over all
$BT$ targets gives
\begin{equation}
  \mathcal L=-\frac{1}{BT}\sum_{b=1}^{B}\sum_{t=1}^{T}
  \log p_{b,t,y_{b,t}}.
  \label{eq:cross-entropy}
\end{equation}
All $BT$ terms are included because every position is valid in these
fixed-length sequences. Padding would require an explicit valid-token mask and
a corresponding change to the denominator.
PyTorch cross-entropy accepts logits directly and combines log-softmax with
indexing in a numerically stable operation. Flattening $[B,T,\Nv]$ to
$[BT,\Nv]$ and $[B,T]$ targets to $[BT]$ preserves their matching $(b,t)$
order. The model computes the loss whenever shifted targets are supplied.
\Cref{app:training} gives the optimizer setup and training step.

Each update clears the previous gradients, differentiates the current scalar
loss, clips the global gradient norm to at most one, and updates the learned
parameters. Automatic differentiation carries gradients through every
learned component. RoPE has no learned table, but its rotations pass
gradients to queries and keys. AdamW decouples weight decay from the adaptive
update \citep{loshchilov2019adamw}; PyTorch supplies tensors, autograd, and
modules \citep{paszke2019pytorch}.

\subsection{Check the training-to-reply path}
\label{sec:invariants}

The supplied example connects the training objective to our opening message.
It fits a repeated six-dialogue corpus, then generates from the formatted
greeting. Greedy decoding produces:
\begin{quote}\small\ttfamily
User: Hello, how are you?\newline
Assistant: I am doing well, thank you.
\end{quote}

This is an end-to-end implementation check: tokenization, the decoder, loss,
parameter updates, and generation work together to fit a known continuation.
It demonstrates controlled fitting, not general language ability or
generalization: the corpus is repetitive, sampled sequences overlap, and the nominal
validation split contains the same dialogue templates. The full recipe and
optional repeated-seed records are given in \cref{app:reproduction}.

Successful fitting alone does not establish correct target alignment,
causality, or agreement with the intended equations. We therefore check the
next-token shift in \cref{sec:windows}, verify that changing future IDs leaves
earlier logits in \cref{eq:logits} unchanged, and compare explicit attention
with PyTorch's optimized implementation. \Cref{app:invariants} details these
and the component-level checks, with the corresponding tests provided in the
repository. They provide a baseline for evaluating the implementation changes
discussed next.

\section{Efficient implementation: preserve the model while reducing work}
\label{sec:implementation}

The preceding sections define what the decoder computes and how its parameters
are learned. We can now ask how to execute that same computation efficiently.
This distinction is essential: an execution optimization should preserve the
specified outputs within numerical tolerance, whereas changing head sharing
or token visibility changes the model itself. The supplied baseline uses
PyTorch's attention dispatch and recomputes prefixes; the caching mechanism
below is an extension to that implementation.

\subsection{KV caching avoids recomputing the prefix}
\label{sec:kv-cache}

\begin{figure}[!t]
  \centering
  \begin{diagramframe}
  \includegraphics[scale=\manuscriptfigurescale]{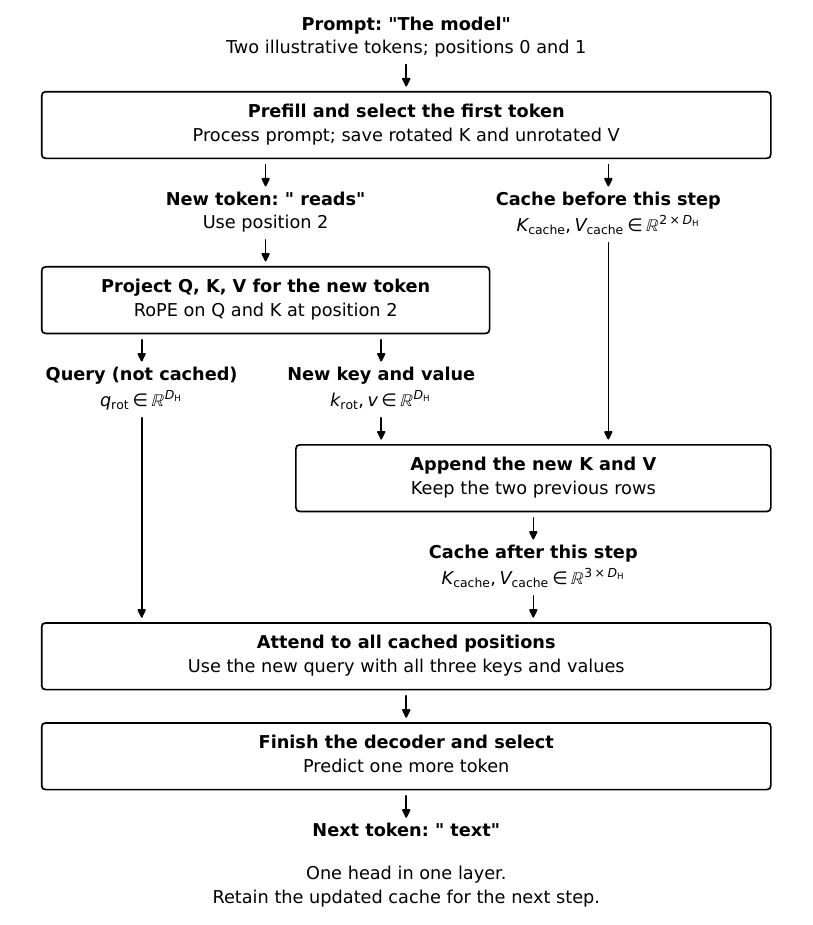}
  \end{diagramframe}
  \caption{Cache construction and reuse for one head, with the head and batch
  indices omitted. Quoted text and the two prompt tokens are schematic.
  Prefill saves rotated keys and unrotated values and selects the first
  continuation. Only the new token's current-layer representation is
  projected; its query and key rotate at position 2.
  Only keys and values are cached: the temporary query attends to all three
  cached positions, including its own. Earlier entries are neither
  recomputed nor rotated again, and the updated cache is retained for the
  next step. Each decoder layer maintains its own cache.}
  \label{fig:kv-cache}
\end{figure}

The loop in \cref{sec:generation} recomputes every earlier position on each iteration. With
evaluation mode, fixed parameters, fixed positions, and a causal mask, adding
a later token cannot change an earlier token's hidden states. An implementation
can therefore save each layer's keys and values and process only the newly
appended token. Processing the whole prompt once is called \emph{prefill};
processing one subsequent token is a \emph{decode step}. Queries need not be
cached because a new step uses only its new query
\citep{shazeer2019fast}.
\Cref{fig:kv-cache} traces prefill and one subsequent decode step, separating
the new query from the cached keys and values and showing how old and new
entries are used together.

For a current prefix of $n$ tokens, $L$ layers, $H_{\mathrm{kv}}$ key/value
heads of width $D_{\mathrm{H}}$, and $B$ sequences, the cache stores
\begin{equation}
  N_{\mathrm{cache}}=2LBnH_{\mathrm{kv}}D_{\mathrm{H}}
  \quad\text{scalar elements}.
  \label{eq:cache-memory}
\end{equation}
The factor two counts keys and values; multiply by bytes per element for
memory. For this model ($L=3$, $H_{\mathrm{kv}}=H=4$, $D_{\mathrm{H}}=24$), one
64-token sequence would require 36,864 float32 elements, or 144 KiB, excluding
weights, temporary activations, and allocator overhead.

With $D_{\mathrm{FFN}}$ proportional to $D$, a fresh full-prefix pass costs
$O(L(nD^2+n^2D))$ for one sequence, whereas a cached step costs
$O(L(D^2+nD))$. These estimates exclude vocabulary scoring and cache-copy
overhead. Caching removes repeated tokenwise projections and FFNs and avoids
recomputing previous query rows; the new query still reads all $n$ keys and
values. Prefill retains its full-prompt cost. Thus the trade-off is linear
persistent cache memory in exchange for less repeated computation, with
attention still linear in prefix length per decode step.

Multi-query attention (MQA) retains $H$ query heads but gives all of them one
shared key head and one shared value head. Grouped-query attention (GQA)
uses $1<H_{\mathrm{kv}}<H$: each group of query heads shares one key/value
pair, with $H_{\mathrm{kv}}$ dividing $H$ for equally sized groups
\citep{shazeer2019fast,ainslie2023gqa}. Relative to MHA, their cache sizes
are $1/H$ and $H_{\mathrm{kv}}/H$, respectively, for fixed $D_{\mathrm{H}}$. They also
reduce key/value projection work and the unique cached data that must be read.
Each query head still forms its own probabilities and output, so the number
of query comparisons is not reduced by the same factor. Sharing changes the
parameterization and can affect model quality; it is not a drop-in cache
optimization for an unchanged MHA checkpoint.

\subsection{Implement cached decoding with rotary positions}
\label{sec:rope-cache}

RoPE and caching are compatible because a key depends on its original
position, not the final sequence length. Let $n$ be the number of tokens
already cached before this step. The next token must use zero-based rotary
position $n$, not position zero.
Project the new row, rotate only its query and key using the cosine/sine row
at $n$, then append along the sequence axis. For one head, we again omit the
head index: $K_{\mathrm{cache}}$ stores rotated keys and $V_{\mathrm{cache}}$
stores unrotated values. The new column vectors are transposed into rows:
\begin{equation}
 \begin{aligned}
 K_{\mathrm{cache}}&\leftarrow
   \operatorname{Concat}_{\mathrm{time}}\!
   (K_{\mathrm{cache}},k_{\mathrm{new}}^{\mathrm{rot}\top}),\\
 V_{\mathrm{cache}}&\leftarrow
   \operatorname{Concat}_{\mathrm{time}}\!
   (V_{\mathrm{cache}},v_{\mathrm{new}}^\top).
 \end{aligned}
 \label{eq:cache-append}
\end{equation}
Every layer and key/value head maintains its own cache pair.
Before appending, each PyTorch cache has shape $[B,H_{\mathrm{kv}},n,D_{\mathrm{H}}]$;
the new slice has shape $[B,H_{\mathrm{kv}},1,D_{\mathrm{H}}]$. Concatenating on
\texttt{dim=-2} increases the length to $n+1$. Cached keys must not be rotated again.
After appending, the one-token query may attend every cached key, including
its own. For a chunk of $c$ new tokens, rotate at positions
$n,\ldots,n+c-1$ and allow a local query $i$ to see global keys $j\le n+i$
(both indices zero-based). A plain top-left triangular mask for a rectangular
query/key matrix would hide valid past keys; the mask must include the offset.

To extend \path{example.py}, add a position offset to the RoPE slicing and
pass one cache pair into and out of each block. Validate each cached logit
against the uncached forward pass with identical positions and evaluation
settings. The baseline supplied here recomputes prefixes and caps them at
the context length. Beyond that limit it crops and renumbers the context;
simply evicting a cached prefix is not generally equivalent, because retained
hidden states may already contain information from discarded tokens. A cache
extension should first be checked within the configured context length.

\subsection{Know where computation and memory go}

For batch size $B$ and $L$ layers, dense attention defines $BHL$ score matrices
of shape $T\times T$. Its leading arithmetic cost is $O(BLT^2D)$ and a naive
implementation stores $O(BLHT^2)$ attention elements for backpropagation.
Across the stack, learned projections and FFNs cost approximately
$O(BLTD^2)$ and $O(BLTD D_{\mathrm{FFN}})$. Constants, saved activations, and
hardware utilization matter in practice; which term dominates depends on both
sequence length and width \citep{vaswani2017attention}.

FlashAttention computes the same exact-attention semantics in tiles to reduce
transfers between slow and fast memory; it is an execution algorithm rather
than a new attention rule, but floating-point results need not be bitwise
identical across kernels \citep{dao2022flashattention}. Mixed precision reduces storage and can
accelerate matrix multiplication, while reductions such as RMS and softmax are
often accumulated in float32. Gradient checkpointing trades recomputation for
activation memory. Distributed methods partition different axes, but each must
preserve the shape and masking contracts established here.

\subsection{Batch useful work and manage variable lengths}

The batch axis introduced in \cref{sec:windows} also affects hardware
utilization. Its benefits must be separated from mathematical complexity.
Batching does not reduce the mathematical work for the same unpadded sequences:
$B$ separate forward passes and one batched pass perform the same leading
number of floating-point operations. Larger matrix operations and reuse of
model weights can, however, improve GPU utilization and throughput
\citep{yu2022orca}. The benefit depends on hardware and workload; a larger
batch also requires more activation memory. Our fixed-length sequences require
no padding. With variable-length examples, padding to the longest sequence
can increase work even when padded entries are excluded from the loss.

Length-based grouping and sequence packing reduce padding waste. Packing
puts several examples into one tensor and must preserve the intended
attention boundaries between unrelated sequences \citep{krell2021packing}.
In serving systems, continuous batching admits and retires requests between
decode iterations to keep the device occupied \citep{yu2022orca}; paged KV
caches reduce memory fragmentation and support flexible allocation
\citep{kwon2023pagedattention}. These techniques address different sources
of waste: paging alone does not remove padding arithmetic.

\section{Conclusion: from the miniature model to modern systems}
\label{sec:modern}

Following one message has connected token representations, causal attention,
nonlinear feature transformations, residual updates, and vocabulary scores
to a runnable decoder. Pre-RMSNorm, RoPE, SwiGLU, bias-free projections, and
a tied vocabulary head give this miniature model a representative modern
design. Likelihood training, generation, and equation-linked tests complete
the example. \Cref{tab:modern-comparison} places these choices alongside the
original Transformer and documented contemporary systems. The comparison
shows how larger models vary their parameter sharing, connectivity, and
residual computation; it is an architectural comparison, not a performance
ranking.

The comparison is limited by public architectural disclosure. In the
documentation reviewed for this comparison, OpenAI lists GPT-6 Astra and
GPT-6.1 Sol, while Anthropic lists Claude Opus 5.5 and Fable 5.1
\citep{openai2026models,anthropic2026models}. The product documentation and
Anthropic system cards reviewed for this comparison do not specify the
normalization, position, FFN, and attention choices needed to fill these cells
\citep{anthropic2026opus55,anthropic2026fable51}. These models therefore have
no architecture rows in the table.

\subsection{Separate model changes from execution changes}

The baseline supports two kinds of development. Fused kernels, tiled
attention, KV caching, and equivalent tensor layouts aim to preserve the
computed function within numerical tolerance. Other changes alter parameterization or information
flow: grouped-query attention shares key/value heads, mixture-of-experts FFNs
activate selected parameter groups \citep{fedus2022switch}, sparse attention changes which positions
communicate, and context-extension methods alter RoPE beyond its training
range. This distinction matters when comparing speed, memory, quality, and
checkpoint compatibility.

Modern systems also depend on choices outside the block: tokenizer coverage,
data filtering, objective mixtures, optimizer schedules, regularization,
instruction tuning, preference optimization, retrieval, tool use, and
evaluation. A correct attention implementation cannot compensate for an
ill-defined data or evaluation pipeline. In particular, conclusions about
parameter count, token count, and compute require experiments at a scale this
miniature example does not cover \citep{hoffmann2022training}.

\begin{landscape}
\thispagestyle{empty}
\AddToShipoutPictureFG*{\AtPageUpperLeft{%
  \put(\dimexpr\paperwidth-55pt\relax,-.5\paperheight){%
    \makebox(0,0){\rotatebox[origin=c]{90}{\normalfont\normalsize\thepage}}}%
}}
\vspace*{\fill}
\begin{table}[H]
  \centering
  \caption{Architectural choices in the original Transformer, documented
  selected contemporary models, and the miniature decoder. For multimodal models,
  the comparison concerns the causal text backbone, not the vision encoder.
  Sources were checked through 13 October 2026.}
  \label{tab:modern-comparison}
  \fontsize{10}{12}\selectfont
  \setlength{\tabcolsep}{4.5pt}
  \begin{tabularx}{\linewidth}{@{}P{0.145\linewidth}P{0.115\linewidth}P{0.175\linewidth}P{0.105\linewidth}P{0.115\linewidth}YP{0.16\linewidth}@{}}
    \toprule
    System & Topology & Attention & Position & FFN\textsuperscript{a} & FFN structure & Norm / layout\\
    \midrule
    \mbox{Transformer (2017)}\newline\citep{vaswani2017attention} & \mbox{Encoder--decoder} & MHA\textsuperscript{b} & \mbox{Added sinusoids} & ReLU\textsuperscript{c} & Dense & LayerNorm / post-norm\\
    \addlinespace[6pt]
    Llama 3\newline\citep{grattafiori2024llama3} & Decoder-only & GQA\textsuperscript{d} & RoPE\textsuperscript{e} & SwiGLU\textsuperscript{f} & Dense & RMSNorm\textsuperscript{g} / pre-norm\\
    \addlinespace[6pt]
    \mbox{GLM-5.3-Flash}\newline\citep{zai2026glm53flash,huggingface2026glm5next} & Decoder-only & KDA\textsuperscript{h} +\newline\mbox{sparse MLA\textsuperscript{i} (DSA\textsuperscript{j})} & NoPE\textsuperscript{k} (text) & \mbox{Clipped SwiGLU} & Dense +\newline\mbox{sparse MoE\textsuperscript{m}} & RMSNorm / pre-norm;\newline mHC\textsuperscript{l}\\
    \addlinespace[6pt]
    Kimi K3\newline\citep{kimi2026k3,kimi2026k3implementation} & Decoder-only & KDA +\newline\mbox{gated MLA} & NoPE (MLA) & SiTU-GLU\textsuperscript{n} & Dense +\newline\mbox{sparse MoE} & RMSNorm / pre-norm;\newline AttnRes\textsuperscript{o}\\
    \addlinespace[6pt]
    \mbox{DeepSeek-V4.1-Flash}\newline\citep{deepseek2026v41,deepseek2026v41implementation} & Causal\newline\mbox{encoder--decoder} & CSA2\textsuperscript{p} +\newline\mbox{SWA\textsuperscript{q} (shared-KV MQA\textsuperscript{r})} & Partial RoPE;\newline YaRN\textsuperscript{s} & \mbox{Clipped SwiGLU} & Sparse MoE & RMSNorm / pre-norm;\newline\mbox{Single-Pass mHC}\\
    \addlinespace[6pt]
    This paper & Decoder-only & MHA & RoPE & SwiGLU & Dense & RMSNorm / pre-norm\\
    \bottomrule
  \end{tabularx}
  \par\smallskip
  \footnotesize\raggedright
  \noindent\begin{minipage}[t]{0.25\linewidth}
    \abbreviationnote{a}{FFN}{feed-forward network}
    \abbreviationnote{b}{MHA}{multi-head attention}
    \abbreviationnote{c}{ReLU}{rectified linear unit}
    \abbreviationnote{d}{GQA}{grouped-query attention}
    \abbreviationnote{e}{RoPE}{rotary position embedding}
    \abbreviationnote{f}{SwiGLU}{Swish gated linear unit}
  \end{minipage}\hfill%
  \begin{minipage}[t]{0.38\linewidth}
    \abbreviationnote{g}{RMSNorm}{root mean square normalization}
    \abbreviationnote{h}{KDA}{Kimi Delta Attention}
    \abbreviationnote{i}{MLA}{multi-head latent attention}
    \abbreviationnote{j}{DSA}{DeepSeek Sparse Attention}
    \abbreviationnote{k}{NoPE}{no explicit positional encoding in the indicated attention path}
    \abbreviationnote{l}{mHC}{manifold-constrained hyper-connections}
  \end{minipage}\hfill%
  \begin{minipage}[t]{0.315\linewidth}
    \abbreviationnote{m}{MoE}{mixture of experts}
    \abbreviationnote{n}{SiTU-GLU}{sigmoid tanh unit gated linear unit}
    \abbreviationnote{o}{AttnRes}{Attention Residuals (block variant in Kimi K3)}
    \abbreviationnote{p}{CSA2}{compressed sparse attention 2}
    \abbreviationnote{q}{SWA}{sliding-window attention}
    \abbreviationnote{r}{MQA}{multi-query attention}
    \abbreviationnote{s}{YaRN}{a RoPE context-extension method}
  \end{minipage}
  \par\medskip
  The FFN column lists the activation/gate.
  FFN structure distinguishes dense layers from sparse expert routing:
  GLM's first three FFNs and Kimi's first FFN are dense; later FFNs use MoE.
  DeepSeek-V4.1-Flash uses MoE throughout its text backbone.
  NoPE does not imply absence of all
  order information: GLM's indexer uses pool-local positional biases, and KDA
  carries sequence order. Unlike the 2017 encoder--decoder, both halves of
  DeepSeek's causal encoder--decoder process one autoregressive stream.
  Decoder global KV is derived from final encoder states and shared across
  layers; local SWA state remains layer-specific. DeepSeek rotates only part
  of each head, applies YaRN in CSA2 layers, and disables YaRN in pure SWA layers.
  These frontier variants are named for comparison, not derived or implemented here.
\end{table}
\vspace*{\fill}
\end{landscape}

\Cref{tab:execution-scope} distinguishes what the supplied code implements
and tests from conditional backends, explained extensions, and methods
outside this paper's scope.

\begin{table}[H]
  \centering
  \caption{Implementation scope for execution and scaling features.
  ``Implemented'' features are exercised by the supplied code and tests;
  ``explained'' features are discussed but not implemented. Features marked
  ``out of scope'' are not developed in this paper.}
  \label{tab:execution-scope}
  \fontsize{10}{12}\selectfont
  \begin{tabularx}{\linewidth}{@{}P{0.30\linewidth}P{0.27\linewidth}Y@{}}
    \toprule
    Feature & Implementation status & Role and scope\\
    \midrule
    Inspectable dense attention & Implemented and tested & Computes scores and the mask explicitly and can return attention weights\\
    \addlinespace[3pt]
    PyTorch SDPA\textsuperscript{a} dispatch & Implemented and tested & Invokes PyTorch's backend selection for causal attention\\
    \addlinespace[3pt]
    FlashAttention & Conditional backend & May be selected by PyTorch on compatible hardware\\
    \addlinespace[3pt]
    KV\textsuperscript{b} cache & Explained & Stores keys and values to avoid repeated prefix computation\\
    \addlinespace[3pt]
    GQA\textsuperscript{c} or MQA\textsuperscript{d} & Explained & Changes KV-head sharing and cache size\\
    \addlinespace[3pt]
    Sparse MoE\textsuperscript{e} FFN\textsuperscript{f} & Out of scope & Replaces the dense FFN with expert routing\\
    \addlinespace[3pt]
    Hybrid attention and \newline residual mixing & Out of scope & Named only in the architectural comparison\\
    \addlinespace[3pt]
    Long context and training scale & Out of scope & Beyond the miniature configuration\\
    \bottomrule
  \end{tabularx}
  \par\smallskip
  \footnotesize\raggedright
  \noindent\begin{minipage}[t]{0.48\linewidth}
    \abbreviationnote{a}{SDPA}{scaled dot-product attention}
    \abbreviationnote{b}{KV}{key/value}
    \abbreviationnote{c}{GQA}{grouped-query attention}
  \end{minipage}\hfill%
  \begin{minipage}[t]{0.48\linewidth}
    \abbreviationnote{d}{MQA}{multi-query attention}
    \abbreviationnote{e}{MoE}{mixture of experts}
    \abbreviationnote{f}{FFN}{feed-forward network}
  \end{minipage}
\end{table}

\FloatBarrier
\subsection{Limitations}

The exposition covers a dense decoder-only model; bidirectional encoders and
encoder--decoder cross-attention are not derived. Its tokenizer and English
micro-corpus prioritize traceability over representativeness. Tests check
specified contracts on small cases, and the training demonstration checks
fitting and generation; neither establishes general language ability or
universal implementation correctness. No language benchmark, architectural
ablation, safety evaluation, or reader study is reported. Recorded runtime
is specific to one CPU environment, and optimized-kernel selection varies
with device and PyTorch build. As summarized in \cref{tab:execution-scope},
KV caching and GQA/MQA are explained extensions. Expert routing, hybrid
attention, alternative residual aggregation, distributed training,
quantization, long-context adaptation, and post-training remain outside the
paper's scope.

\subsection{A reconstruction checklist}

\begin{enumerate}
  \item Configure and fit (or load) a subword tokenizer; define
        $\Nv,T_{\max},D,H,L$, and choose even $D_{\mathrm{H}}=D/H$ for RoPE.
  \item Encode one prefix as $[T]$ IDs and look up
        $X^{(0)}\in\R^{T\times D}$.
  \item RMS-normalize with learned scale; apply learned Q/K/V projections.
  \item Reshape to heads, rotate queries and keys with RoPE, scale scores,
        apply the causal mask, softmax, and mix values.
  \item Concatenate heads, apply learned $W_O$, and add the first residual.
  \item RMS-normalize again; apply SwiGLU and add the second residual.
  \item Repeat $L$ blocks; final-normalize and project to $[T,\Nv]$ logits.
  \item Select and append one ID repeatedly; then detokenize.
  \item For training, add batch dimension $B$, shift targets, compute
        cross-entropy, backpropagate, and update learned parameters.
  \item Verify shapes, causality, normalization, RoPE, gradients, overfitting,
        generation, and tokenizer round trips before optimizing performance.
\end{enumerate}

After reconstruction, an extension should state both what changes and what
must remain true. For a cache, compare every next-token logit with full-prefix
inference, then measure memory and latency as the prefix grows. For GQA,
report the KV-head count and the resulting parameter and cache sizes, retrain,
and compare on the same held-out data. For a new corpus, split by document,
fit the tokenizer on the training partition, and report cross-entropy on
held-out documents. These experiments
connect the equations and tests to future development without requiring a
large model to begin investigating a well-defined question.

The resulting model makes the opening message-to-reply process explicit:
what each position represents, where it retrieves information, how it
transforms features and scores continuations, and how training changes its
parameters. These questions also guide the study of larger architectures.

\section*{Code, data, and artifact availability}

The PyTorch implementation, synthetic corpus, tests, and experiment records
are available at \url{https://github.com/ometry/modern-decoder-only-transformers}.
\Cref{sec:reproducibility} documents setup and reproduction. The implementation
trains from random initialization on the dialogues in \path{Code/example.py}.

\FloatBarrier
\appendix
\section{Implementation and reproducibility: setup and code excerpts}
\label{sec:reproducibility}

This appendix provides environment setup, code excerpts, implementation
checks, and reproduction details for \path{Code/example.py}. The excerpts follow the main exposition.
Standalone sessions include their imports and inputs; method-body excerpts
specify the module and constructor state they require.

\subsection{Set up the environment and locate the implementation}
\label{app:environment}

Python 3.12 is the reference runtime. From the project root, create an
isolated environment and install the recorded versions:
\begin{lstlisting}[language={}]
python3 -m venv .venv
.venv/bin/python -m pip install torch==2.13.0 tokenizers==0.23.1
.venv/bin/python -m pip install numpy==2.5.2 matplotlib==3.11.1 pytest==8.4.2
.venv/bin/python -m pytest Code/test_transformer.py -q
.venv/bin/python Code/example.py --device cpu
\end{lstlisting}
On Windows, replace \path{.venv/bin/python} with
\path{.venv\Scripts\python.exe}. The same pins are stored in
\path{Code/requirements.txt}. After installation, the last two commands run
the invariant tests and one end-to-end example. Repeating the recorded seeds
is optional; \cref{app:reproduction} gives the separate command.

\path{Code/example.py} is the canonical implementation. Its
\texttt{DecoderConfig} defines widths, heads, layers, context length, and dropout.
\texttt{RMSNorm}, \texttt{RotaryPositionEmbedding}, \texttt{CausalSelfAttention},
\texttt{FeedForward}, and \texttt{DecoderBlock} implement the corresponding
operations in the paper; \texttt{TransformerDecoder} combines them with token
embeddings and the tied vocabulary head. The same file defines
\texttt{train\_tokenizer}, the six-dialogue \texttt{CORPUS},
\texttt{make\_batch}, and the training and generation entry points.

\path{Code/test_transformer.py} checks the contracts detailed in \cref{app:invariants}.
\path{Code/reproduce.py} optionally repeats the recorded seeds and exports metrics.
\Cref{app:reproduction} documents the recorded fitting results.

\subsection{Tokenize the message and look up embedding rows}
\label{app:tokens}

The complete tokenizer function below implements the policy in
\cref{sec:tokens}. It delegates merge learning and encoding to Hugging Face
Tokenizers.
The byte alphabet and one special token set the minimum vocabulary size;
the checks reject empty training text or a vocabulary below that minimum.
\par\noindent\begin{minipage}{\linewidth}
\begin{lstlisting}
from tokenizers import Tokenizer, decoders, models, pre_tokenizers, trainers

def train_tokenizer(text: str, vocab_size: int = 400) -> Tokenizer:
    if not text:
        raise ValueError("training text must not be empty")
    alphabet = pre_tokenizers.ByteLevel.alphabet()
    if vocab_size < len(alphabet) + 1:
        raise ValueError("vocabulary must cover bytes plus <unk>")
    tokenizer = Tokenizer(models.BPE(unk_token="<unk>"))
    tokenizer.pre_tokenizer = pre_tokenizers.ByteLevel(add_prefix_space=False)
    tokenizer.decoder = decoders.ByteLevel()
    trainer = trainers.BpeTrainer(
        vocab_size=vocab_size, min_frequency=2, show_progress=False,
        special_tokens=["<unk>"], initial_alphabet=alphabet,
    )
    tokenizer.train_from_iterator([text], trainer=trainer)
    return tokenizer

\end{lstlisting}
\end{minipage}

After setup, change to \path{Code/} and start an interactive session with
\path{../.venv/bin/python} on macOS or Linux.
It imports the canonical function and corpus from \path{example.py}.
\texttt{CORPUS} contains the six dialogues repeated 64 times.
The encode--decode assertion checks that the IDs recover the exact string
in \cref{eq:token-ids}; \texttt{pieces} and \texttt{token\_ids} are the
two aligned rows in \cref{fig:token-windows}.
\par\noindent\begin{minipage}{\linewidth}
\begin{lstlisting}
from example import CORPUS, train_tokenizer

tokenizer = train_tokenizer(CORPUS, vocab_size=400)
text = "User: Hello, how are you?\nAssistant:"
encoding = tokenizer.encode(text)
pieces, token_ids = encoding.tokens, encoding.ids
assert tokenizer.decode(token_ids) == text
\end{lstlisting}
\end{minipage}

Continue that session with the row lookup in
\cref{eq:lookup,eq:token-embed}. The numeric arguments are $\Nv=400$ and
$D=96$, and \texttt{token\_ids} is the list just produced by the tokenizer.
The resulting variable \texttt{x\_tok} represents $X^{(0)}$.
\par\noindent\begin{minipage}{\linewidth}
\begin{lstlisting}
import torch
from torch import nn

token_ids_tensor = torch.tensor(token_ids, dtype=torch.long)  # [T]
token_embedding = nn.Embedding(num_embeddings=400,
                               embedding_dim=96)
x_tok = token_embedding(token_ids_tensor)                     # [T,D]
assert x_tok.shape == (len(token_ids), 96)
\end{lstlisting}
\end{minipage}
This standalone lookup uses PyTorch's default random initialization, unlike
the standard-deviation-0.02 initialization in the complete decoder.
Neither initialization itself supplies linguistic knowledge.

\par\noindent\begin{minipage}{\linewidth}
To assemble the complete model, continue the same session with the canonical
classes. The vocabulary size comes from the fitted tokenizer, not from a
class default; all remaining dimensions match the miniature configuration
used in the paper. This creates an untrained decoder. The training procedure
in \cref{app:training} supplies its learned parameters.
\begin{lstlisting}
from example import DecoderConfig, TransformerDecoder

config = DecoderConfig(
    vocab_size=tokenizer.get_vocab_size(), context_length=64,
    d_model=96, n_heads=4, n_layers=3, dropout=0.0,
)
model = TransformerDecoder(config)
\end{lstlisting}
\end{minipage}

\subsection{Project queries, keys, and values, then compute attention}
\label{app:attention}

These excerpts are parts of \texttt{CausalSelfAttention.forward}, not
standalone sessions. Its input \texttt{x} is the normalized residual tensor
$[B,T,D]$ in \cref{eq:normalized-input}. The constructor creates bias-free
\texttt{q\_proj}, \texttt{k\_proj}, and \texttt{v\_proj} linear layers,
sets \texttt{self.n\_heads}$=H$ and
\texttt{self.head\_dim}$=D_{\mathrm{H}}$, and creates
\texttt{self.rope}, a \texttt{RotaryPositionEmbedding} module.
Each projection produces width $D$ for all heads together; reshaping and
transposition expose tensors of shape $[B,H,T,D_{\mathrm{H}}]$.
PyTorch's \texttt{nn.Linear} stores weights as
$[\text{output width},\text{input width}]$ and transposes them during the
forward operation, whereas \cref{eq:qkv} writes right-multiplication by
$[D,D_{\mathrm{H}}]$ per-head matrices.
The projections, head-axis rearrangement, and rotation implement
\cref{eq:qkv,eq:rope-rotation}:
\par\noindent\begin{minipage}{\linewidth}
\begin{lstlisting}
batch_size, sequence_length, _ = x.shape
q = self.q_proj(x).view(batch_size, sequence_length,
                        self.n_heads, self.head_dim)
k = self.k_proj(x).view(batch_size, sequence_length,
                        self.n_heads, self.head_dim)
v = self.v_proj(x).view(batch_size, sequence_length,
                        self.n_heads, self.head_dim)
q, k, v = (tensor.transpose(1, 2) for tensor in (q, k, v))
q, k = self.rope(q, k)  # [B,H,T,head_dim]; v is unchanged
\end{lstlisting}
\end{minipage}

Continue within the same method using the resulting \texttt{q},
\texttt{k}, \texttt{v}, and \texttt{sequence\_length}.
The constructor's \texttt{causal\_mask} is a Boolean lower-triangular
buffer with shape $[1,1,T_{\max},T_{\max}]$, and
\texttt{self.attention\_dropout} is \texttt{nn.Dropout(config.dropout)}.
The following inspectable path implements
\cref{eq:attention-scores,eq:causal-mask,eq:attention-weights,eq:attention}.
Float32 softmax improves numerical stability; the result is cast back to
the score dtype before multiplication by values.
\par\noindent\begin{minipage}{\linewidth}
\begin{lstlisting}
from math import sqrt
import torch
import torch.nn.functional as F

scores = q @ k.transpose(-2, -1) / sqrt(self.head_dim)
allowed = self.causal_mask[:, :, :sequence_length, :sequence_length]
scores = scores.masked_fill(~allowed, torch.finfo(scores.dtype).min)
weights = F.softmax(scores.float(), dim=-1).to(scores.dtype)
attended = self.attention_dropout(weights) @ v
# scores, weights: [B,H,T,T]; attended: [B,H,T,head_dim]
\end{lstlisting}
\end{minipage}
The implementation additionally supports optional \emph{attention-weight
dropout}, distinct from dropout on the projected update $U$ in
\cref{eq:attention-residual}. When enabled during training, it acts on $A$
before multiplication by $V$, giving $O=\operatorname{Dropout}(A)V$.
It independently zeros entries and rescales retained entries by the inverse
keep probability. The original softmax matrix $A$ still has rows summing to
one; its dropped-out, rescaled copy need not. Attention-weight dropout is
disabled during evaluation and has probability zero in our training
demonstration, so both use $O=AV$ in \cref{eq:attention}.
The canonical module uses this path when
weights are requested; otherwise it delegates the same scaled, causal
attention operation to PyTorch's optimized attention interface.

\subsection{Transform features and assemble the decoder}
\label{app:decoder}

The first excerpt is the body of \texttt{FeedForward.forward}, implementing
\cref{eq:ffn}. Its input \texttt{x} is the normalized residual
$[B,T,D]$. The constructor creates bias-free \texttt{gate\_proj} and
\texttt{up\_proj} maps from $D$ to $D_{\mathrm{FFN}}$,
\texttt{down\_proj} from $D_{\mathrm{FFN}}$ to $D$, and
\texttt{self.dropout} as \texttt{nn.Dropout(config.dropout)}.
The product is elementwise; the output is added to the residual as in
\cref{eq:ffn-residual}.
\par\noindent\begin{minipage}{\linewidth}
\begin{lstlisting}
import torch.nn.functional as F

gated = F.silu(self.gate_proj(x)) * self.up_proj(x)
out = self.dropout(self.down_proj(gated))
# gated: [B,T,D_FFN]; out: [B,T,D]
\end{lstlisting}
\end{minipage}

The next excerpt is the central path in \texttt{TransformerDecoder.forward}.
Its input \texttt{token\_ids} has shape $[B,T]$. The constructor creates
\texttt{token\_embedding}, the \texttt{blocks} list,
\texttt{final\_norm}, and \texttt{lm\_head}, tying the head's weight to
the embedding table. It also creates \texttt{embedding\_dropout},
an \texttt{nn.Dropout(config.dropout)} layer after lookup.
Each block performs the attention and FFN residual updates; the final line
implements \cref{eq:logits} for the batch.
\par\noindent\begin{minipage}{\linewidth}
\begin{lstlisting}
x = self.embedding_dropout(self.token_embedding(token_ids))
for block in self.blocks:
    x = block(x)
logits = self.lm_head(self.final_norm(x))  # [B,T,N_v]
\end{lstlisting}
\end{minipage}
The complete method returns a pair: logits and an optional loss.
Without targets the loss is \texttt{None}; with targets it computes
\cref{eq:cross-entropy}. Generation below uses only the logits.

\subsection{Generate by appending the highest-scoring ID}
\label{app:generation}

This complete function illustrates the greedy loop in \cref{sec:generation}.
Run it from \path{Code/}; \texttt{model} is a trained
\texttt{TransformerDecoder}, and \texttt{token\_ids} is a long-integer
tensor of shape $[B,T]$ containing the encoded prompt.
The decorator disables gradient recording; evaluation mode disables dropout.
Each iteration crops to the model's context limit, selects one final-row ID,
and appends it along the sequence axis.
\par\noindent\begin{minipage}{\linewidth}
\begin{lstlisting}
import torch
from torch import Tensor
from example import TransformerDecoder

@torch.no_grad()
def generate_greedily(model: TransformerDecoder,
                      token_ids: Tensor,
                      max_new_tokens: int) -> Tensor:
    model.eval()
    for _ in range(max_new_tokens):
        context = token_ids[:, -model.config.context_length:]
        logits, _ = model(context)
        next_id = logits[:, -1, :].argmax(dim=-1, keepdim=True)
        token_ids = torch.cat((token_ids, next_id), dim=1)
    return token_ids
\end{lstlisting}
\end{minipage}
The function returns the prompt and appended IDs, not decoded text.
For one conversation, decode its single output row with the fitted tokenizer.
The repository's \texttt{TransformerDecoder.generate} additionally supports
the temperature and candidate filtering defined in
\cref{eq:sampling,eq:filtered-sampling}.

\subsection{Align next-token targets and stack a batch}
\label{app:windows}

This standalone session makes the target shift and batch axis in
\cref{sec:windows,tab:training-shapes} visible. Its integers are arbitrary
token IDs. Taking starts zero and one gives $B=2$ sequences with $T=4$
input positions each.
The first two assertions check the slices; the last checks their common shape.
\par\noindent\begin{minipage}{\linewidth}
\begin{lstlisting}
import torch

data = torch.tensor([10, 11, 12, 13, 14, 15], dtype=torch.long)
T, starts = 4, [0, 1]  # two sequences, so B = 2
inputs = torch.stack([data[s:s + T] for s in starts])
targets = torch.stack([data[s + 1:s + T + 1] for s in starts])
assert inputs.tolist() == [[10, 11, 12, 13], [11, 12, 13, 14]]
assert targets.tolist() == [[11, 12, 13, 14], [12, 13, 14, 15]]
assert inputs.shape == targets.shape == (2, 4)
\end{lstlisting}
\end{minipage}
The actual \texttt{make\_batch} function uses the same slicing and stacking
operations, but randomly samples the $B$ start positions from the corpus.
Each start must leave $T+1$ available IDs.

\subsection{Differentiate the loss and update parameters}
\label{app:training}

The following functions implement one update from \cref{sec:loss}.
Pass a decoder instance as \texttt{model} and the $[B,T]$ tensors in
\cref{app:windows} as \texttt{inputs} and \texttt{targets}.
The optimizer returned by \texttt{make\_optimizer} is the argument of
\texttt{train\_step}.
Supplying targets makes the decoder return the cross-entropy loss.
\par\noindent\begin{minipage}{\linewidth}
\begin{lstlisting}
import torch

def make_optimizer(model):
    return torch.optim.AdamW(model.parameters(), lr=3e-3, weight_decay=0.01)

def train_step(model, optimizer, inputs, targets):
    model.train()
    _, loss = model(inputs, targets)
    assert loss is not None
    optimizer.zero_grad(set_to_none=True)
    loss.backward()
    torch.nn.utils.clip_grad_norm_(model.parameters(), max_norm=1.0)
    optimizer.step()
    return loss.item()
\end{lstlisting}
\end{minipage}
Clearing gradients prevents accumulation across updates. Backpropagation
differentiates \cref{eq:cross-entropy}, clipping limits the global gradient
norm to one, and the optimizer updates all learned parameters.
These illustrative functions show one step; the canonical training entry
point also draws batches, repeats steps, records losses, and generates a reply.

\subsection{Check mathematical and data contracts}
\label{app:invariants}

The fourteen tests in \path{Code/test_transformer.py} support the verification
in \cref{sec:invariants}. They connect the mathematical definitions and data
interfaces to observable behavior. Run them with the command in
\cref{app:environment} before interpreting a training result:
\begin{enumerate}
 \item \emph{Token and shape contracts.} Encoding and decoding recover the
       training text, and learned pieces combine characters. The number of
       heads must divide $D$. Generation appends the requested number of valid IDs.
       These checks cover the interfaces in \cref{eq:token-ids,eq:qkv,eq:sampling}
       before interpreting any linguistic output.
 \item \emph{Rowwise normalization.} With $g=\boldsymbol{1}$ and small
       $\varepsilon$, each normalized row has mean square approximately one.
       A separate test sets a nonuniform $g$ and compares every row with
       \cref{eq:rmsnorm}. This detects normalization over the wrong axis or
       an incorrectly broadcast scale in \cref{eq:normalized-input}.
 \item \emph{Position geometry.} Tests preserve query/key lengths under
       \cref{eq:rope-rotation}, leave position zero unchanged, and rotate
       later positions. A further test shifts both positions equally and
       checks the shift invariance implied by \cref{eq:rope-relative}.
       Together these check length preservation and relative-position
       behavior; an error that preserves both invariants can still require
       inspection of the rotation formula.
 \item \emph{Attention probabilities and causality.} With dropout disabled,
       for every head $h$, each row of $A^{(h)}$ sums to one and all entries above the diagonal
       are zero, as required by \cref{eq:attention-weights,eq:causal-mask}. A separate
       end-to-end test changes only future input IDs and checks that earlier
       logits in \cref{eq:logits} are unchanged. This tests the whole decoder,
       not just the local mask buffer.
 \item \emph{Execution equivalence.} On identical inputs and weights, the
       inspectable attention path and PyTorch SDPA agree within
       $\mathrm{rtol}=10^{-5}$ and $\mathrm{atol}=10^{-6}$. This guards the
       mathematical calculation in
       \cref{eq:attention-scores,eq:attention-weights,eq:attention} while allowing ordinary
       floating-point differences. It does not certify every device or dtype.
 \item \emph{Supervision and learning.} On a synthetic increasing-ID stream,
       stacked sequences retain the one-position target shift in
       \cref{sec:windows}. Explicitly indexed log probabilities match the
       flattened cross-entropy in \cref{eq:cross-entropy}. Another test checks
       finite, nonzero gradients at $E$, and a tiny deterministic
       task must reduce its loss below 0.1 and below one tenth of its initial
       value. Together these detect misaligned labels, disconnected gradients,
       and broken update paths.
\end{enumerate}
These tests check necessary contracts on small, controlled cases and help
localize failures when a reader changes a component: a cache should preserve
logits, a different head-sharing scheme should preserve shapes and causality,
and a new training dataset should preserve target alignment.

\subsection{Optional multi-seed reproduction check}
\label{app:reproduction}

The short demonstration in \cref{sec:training} can be repeated across random
seeds as an additional implementation check. These repetitions probe whether
the fitting result depends on one particular initialization and sequence of
sampled training sequences; they are not a comparison of architectures or an
evaluation of general language ability. From the environment in
\cref{app:environment}, the optional command is:
\begin{lstlisting}[language={}]
.venv/bin/python Code/reproduce.py --output reproduced_metrics.csv
\end{lstlisting}
The script uses seeds 3, 7, 11, 19, and 23 on CPU. The command writes the
per-seed losses, runtimes, and reply checks to a separate CSV for comparison
with \path{Code/reproducibility_metrics.csv}. Use \texttt{--seeds} to select
a different seed list.

The tokenizer is fitted on the full synthetic corpus of six fixed dialogues
repeated 64 times. The resulting 12,608 IDs are split into contiguous 90/10
training and nominal validation partitions. Each recorded run trains for 300
steps with vocabulary
size $\Nv=400$, context length $T=64$, model width $D=96$, $H=4$ heads,
$L=3$ blocks, batch size $B=16$, AdamW learning rate $3\times10^{-3}$,
weight decay 0.01, and no dropout. Losses are evaluated at step zero and every
25 steps, averaging ten sampled batches from each split. Separate seeded
generators select training and evaluation sequences, so reporting does not
perturb optimization.

The runs used an arm64 CPU with Python 3.12.13, PyTorch 2.13.0, and Tokenizers
0.23.1. At step 300, mean training and nominal validation cross-entropies were
$0.0226\pm0.0008$ and $0.0233\pm0.0022$. Each $\pm$ value is the sample standard
deviation across five seeds, not a confidence interval. A uniform predictor
would have loss $\log 400\approx5.99$. All five runs used greedy decoding
to append ten IDs to the formatted greeting and exactly reproduced the reply
shown in the main text.

These records document controlled fitting only. The corpus is synthetic and
repetitive, sampled sequences overlap, and the nominal validation split contains
the same six dialogue templates as training. No independent-document
generalization, baseline, ablation, or downstream task is evaluated. The
equation-linked tests in \cref{app:invariants}, rather than repeated fitting,
check the stated software contracts. Runtime is specific to the recorded CPU
environment and is not a performance benchmark.

\bibliographystyle{tfs}
\bibliography{references}
\end{document}